\documentclass[preprint,12pt]{elsarticle}
\usepackage{lmodern}
\usepackage{amsmath,amssymb}
\usepackage{booktabs}
\usepackage{array}
\usepackage{adjustbox}
\usepackage{graphicx}
\usepackage{caption}
\usepackage{xcolor}
\usepackage{hyperref}
\usepackage{lineno}

\journal{Neurocomputing}
\usepackage{colortbl}
\usepackage{multirow}
\usepackage{tabularray}

\newcommand{\cistack}[2]{\if\relax\detokenize{#2}\relax #1\else{\renewcommand{\arraystretch}{1}\begin{tabular}[c]{@{}c@{}}\rule{0pt}{2.3ex}#1\\[-2pt]{\scriptsize #2}\rule[-1.1ex]{0pt}{0pt}\end{tabular}}\fi}
\newlength{\grpH}

\newcommand{\grplabelC}[1]{\setbox0\hbox{\cistack{0}{[0]}}\setlength{\grpH}{\dimexpr\ht0+\dp0\relax}\raisebox{-0.5\grpH}[0pt][0pt]{#1}}
\usepackage{placeins}
\usepackage{float}
\usepackage{rotating}
\begin{document}
%%\linenumbers
\begin{frontmatter}
\title{REFILL: Post-Answer Cache Completion with Pixel Pre-Pruning for Efficient Multi-Turn Vision-Language Models}
\author{Minyoung Lee}
\ead{lmo970901@hanyang.ac.kr}
\author{Ki-Seok Chung\corref{cor1}}
\ead{kchung@hanyang.ac.kr}
\cortext[cor1]{Corresponding author}
\affiliation{organization={Department of Electronic Engineering, Hanyang University},
            city={Seoul},
            postcode={04763},
            country={South Korea}}

\begin{abstract}
High-resolution vision-language models process numerous visual tokens, making inference computationally expensive. Visual token pruning reduces this cost, but many methods focus on single-turn inference. In multi-turn interactions, users may ask different questions about the same image. Reusing a cache pruned for the first question may prevent access to information needed later, while recomputing the visual context incurs repeated computation. We propose REFILL, a training-free method that separates first-answer computation from reusable visual key-value (KV) cache preparation. REFILL applies resolution-corrected pixel pruning before visual encoding and selects question-relevant tokens at an intermediate language-model layer for the first answer. Afterward, it completes the retained pool's upper-layer KV cache from stored hidden states, allowing subsequent questions to select different subsets. Across six benchmarks on InternVL3, InternVL3.5, and Qwen2.5-VL, REFILL speeds up the first answer by 1.39--1.43$\times$ on InternVL and 1.16--1.17$\times$ on Qwen2.5-VL in GPU time, excluding CPU preprocessing, while keeping six-task mean accuracy within 1.2 points of inference without visual-token pruning on first and later turns. In document dialogs with accumulated history, completion significantly improves later-turn accuracy over reusing the visual cache pruned for the first question in five of six model--task pairs, by 3.4--22.1 points. Completion adds computation, but its latency can be hidden when sufficient idle time and spare GPU capacity are available between turns.
\end{abstract}

\end{frontmatter}

\section{Introduction}
\label{sec:intro}

\begin{figure*}[!tbp]
\centering
\begin{minipage}[b]{0.55\linewidth}\centering\includegraphics[width=\linewidth]{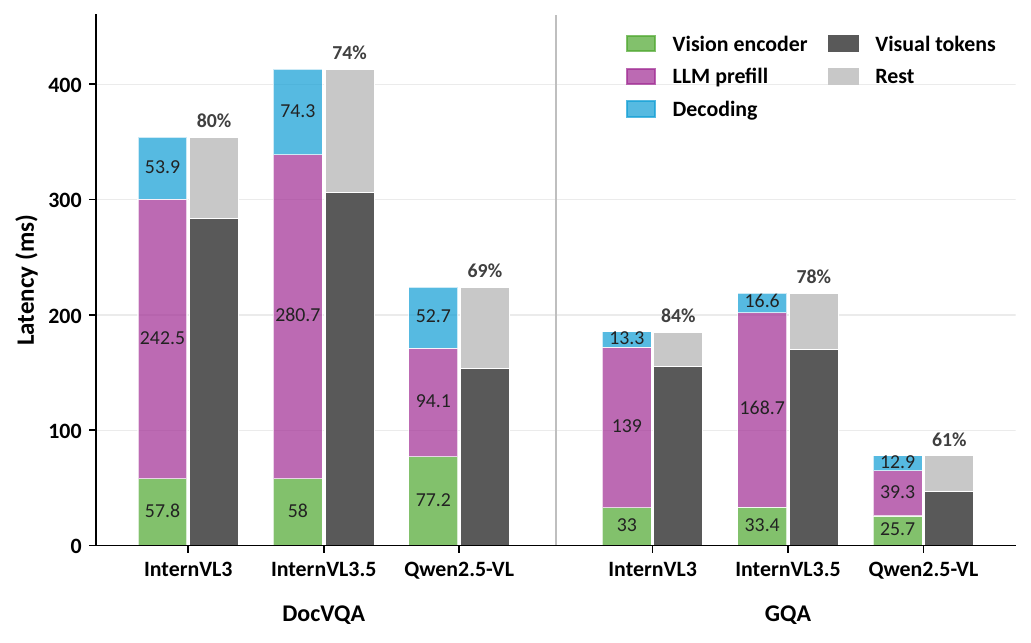}\\[2pt]\footnotesize (a)\end{minipage}\hfill
\begin{minipage}[b]{0.42\linewidth}\centering\includegraphics[width=\linewidth]{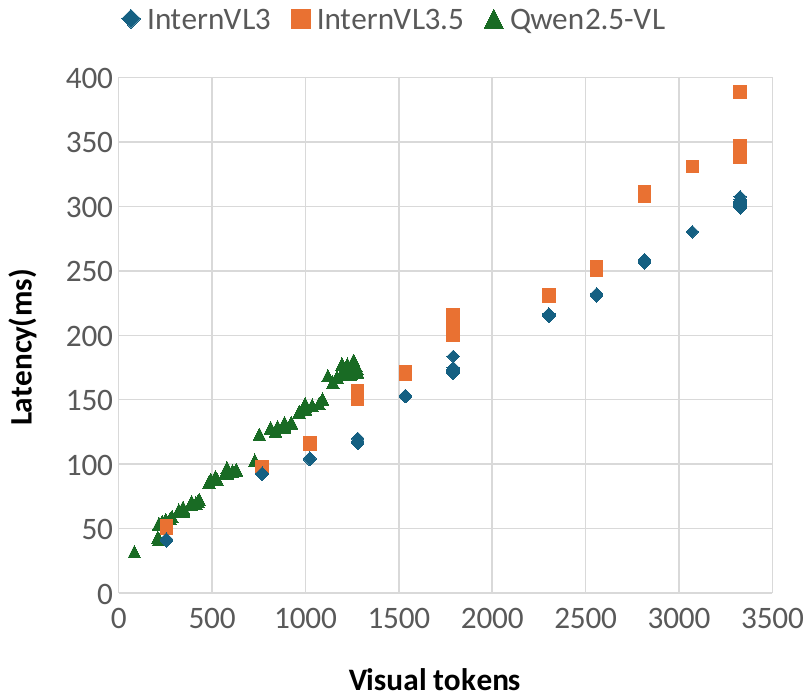}\\[2pt]\footnotesize (b)\end{minipage}
\caption{First-turn latency without visual-token pruning: (a) Per-stage time and estimated visual-token latency share on DocVQA and GQA; (b) Time to the first answer token versus the number of visual tokens.}
\label{fig:ttft}
\end{figure*}

High-resolution vision-language models (VLMs) perform well on questions about fine visual detail in documents, charts, and complex infographics. As the input resolution grows, however, the vision encoder produces thousands of visual tokens, making up roughly 90\% or more of the input prompt, and accounting for an estimated 61--84\% of the first-turn latency (Fig.~\ref{fig:ttft}(a)). The prefill cost therefore increases substantially, and the time to first token (TTFT) grows roughly linearly with the number of visual tokens (Fig.~\ref{fig:ttft}(b)). Many visual-token pruning and merging methods have been proposed to reduce this cost, but most consider a single question and answer.

In real deployments, users may ask several different questions about a single image, often an overview first and then specific values in a table or annotation~\cite{visdial,mmdu}. The responsiveness of such a dialog depends on how efficiently the key-value (KV) cache of the visual prefix can be reused in the following turns.
Existing pruning methods are limited in this regard. Question-aware methods keep only the tokens relevant to the first question, so later questions may require visual tokens that are no longer available. We refer to reusing the visual KV cache pruned for the first question, without recomputation or completion, as \texttt{Frozen Reuse}. Re-prefilling for each question restores access to those regions but incurs repeated computation. Question-agnostic compression provides a reusable cache but may discard important text and chart details needed later. SparseVILA~\cite{sparsevila} selects a question-agnostic pool and retrieves question-relevant KV entries during decoding, but the whole pool still passes through every layer of the language model before the first answer, so cache preparation remains on the critical path of the first answer.
This preparation, however, need not precede the first answer. The first answer can be generated using a question-relevant subset, while the cache for the entire retained pool can be completed afterward for subsequent questions.

Based on this observation, we propose REFILL, a training-free method that separates first-answer computation from the preparation of the reusable visual KV cache. Before visual encoding, REFILL removes image regions with low variation using a resolution-corrected pixel rule to form
a shared visual-token pool $P$. The entire pool passes through the lower LLM layers, but only a question-relevant subset continues through the upper layers for the first answer. After returning the answer, REFILL completes the upper-layer visual KV cache for all tokens in $P$ from stored hidden states, allowing subsequent questions to select different subsets. This completion can run between turns when sufficient time and GPU capacity are available. Under the same fixed prefix, causal mask, and position indices, the completed visual cache matches the cache obtained by full-depth prefill of $P$ in exact arithmetic.
We refer to inference without visual-token pruning as \texttt{Dense Inference}.
On six benchmarks with InternVL3, InternVL3.5 and Qwen2.5-VL, REFILL speeds up the first answer over \texttt{Dense Inference} by 1.39--1.43$\times$ on InternVL and 1.16--1.17$\times$ on Qwen2.5-VL in GPU time, excluding CPU preprocessing, over repeated runs, with six-task mean accuracy within 1.2 points on first and later turns. In document dialogs with accumulated history, REFILL achieves higher later-turn accuracy than \texttt{Frozen Reuse} in five of six model--task pairs by 3.4--22.1 points. Even though completion incurs additional GPU computation, such latency overhead can be hidden with sufficient idle time and spare GPU capacity between turns. 
Our contributions are as follows:
\begin{itemize}
\item A post-answer completion schedule that generates the first answer using a reduced set of visual tokens and completes the reusable visual KV cache afterward, together with the condition under which the completed cache matches a full-depth prefill.
\item A training-free, resolution-corrected pixel rule that builds the shared visual pool before encoding, implemented for both the tiled InternVL encoder and the dynamic-resolution Qwen2.5-VL encoder.
\item An evaluation of first-answer latency, completion cost, and later-turn accuracy under independent questions and accumulated dialog history.
\end{itemize}

\section{Background and related work}
\label{sec:related}

\subsection{Background: VLM inference and multi-turn interaction}

\begin{figure}[!tbp]
\centering
\includegraphics[width=0.9\linewidth]{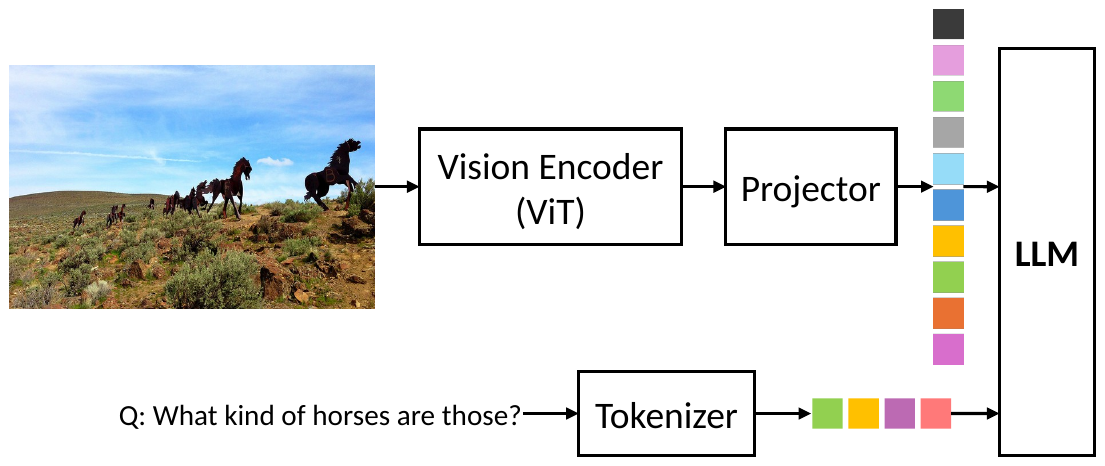}
\caption{Typical architecture of a vision-language model.}
\label{fig:vlm}
\end{figure}

\begin{figure}[!tbp]
\centering
\includegraphics[width=\linewidth]{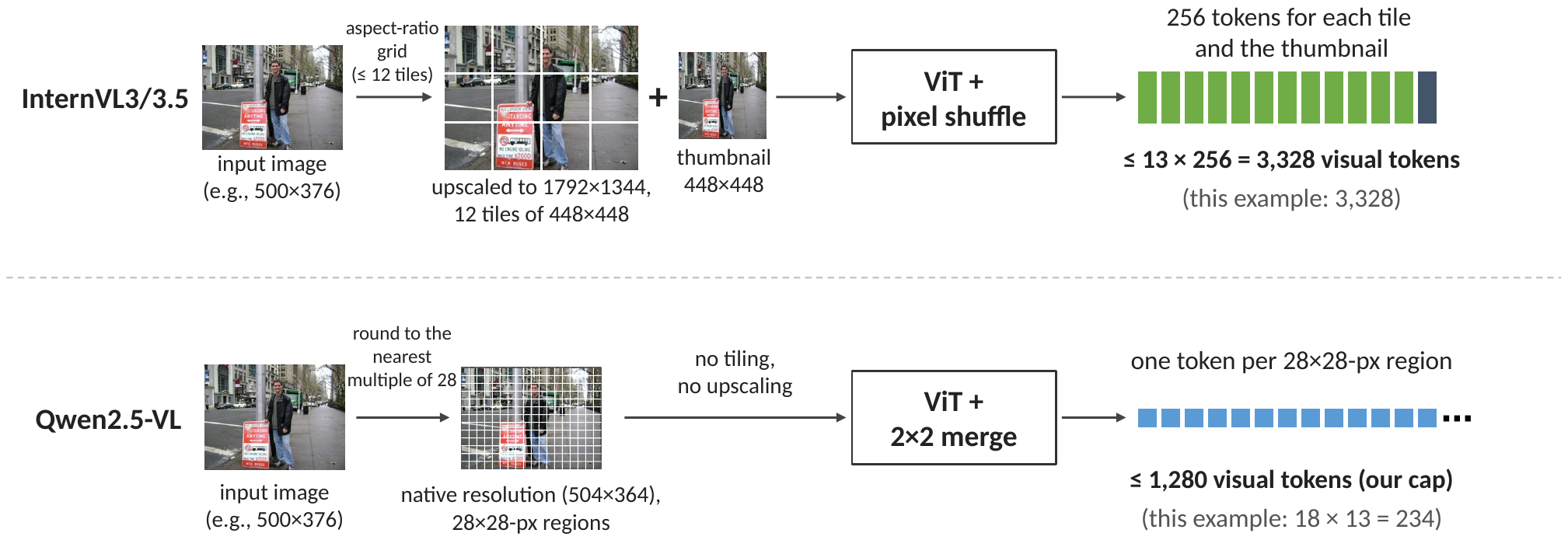}
\caption{Visual tokenization of InternVL and Qwen2.5-VL.}
\label{fig:tokenization}
\end{figure}

The evaluated VLMs use a projector to map vision-encoder features into the embedding space of a decoder-only large language model (LLM), following the architecture used in LLaVA~\cite{llava} (Fig.~\ref{fig:vlm}). InternVL~\cite{internvl3,internvl35} splits a high-resolution image into fixed-size tiles and a thumbnail, and Qwen2.5-VL~\cite{qwen25vl} resizes it dynamically while preserving its aspect ratio (Fig.~\ref{fig:tokenization}). High-resolution inputs can produce thousands of visual tokens, increasing attention computation during prefill and KV-cache reads during decoding.

In multi-turn inference, a user may ask several different questions ($q_1, q_2, \dots$) about a single image. Because the image tokens form a fixed visual prefix under causal attention, the visual KV cache built in the first turn can be reused in the following turns without recomputation. Later turns either discard the previous question--answer text and reuse only the visual cache or keep appending it after the visual cache.

\subsection{Related work}
\paragraph{Question-aware token reduction inside the LLM}
\label{sec:rw_qaware}

FastV~\cite{fastv} prunes visual tokens that receive little attention from the last prompt token after an early layer. PyramidDrop~\cite{pyramiddrop} repeats this over several stages. SparseVLM~\cite{sparsevlm} scores visual tokens using question-related text tokens and recycles pruned information. PriorTR~\cite{priortr} corrects the text--visual attention for a question-independent prior. When visual tokens are removed at an intermediate LLM layer, subsequent layers do not compute their KV entries. Recomputing the visual context for each question repeats the prefill computation, whereas reusing the reduced cache (\texttt{Frozen Reuse}) prevents later questions from accessing the discarded tokens.

\paragraph{Question-agnostic visual compression}
\label{sec:rw_qagnostic}

Question-agnostic compression reduces tokens from visual features alone, extending token pruning and merging for vision transformers (ViTs)~\cite{dynamicvit,tome} to VLMs. VisionZip~\cite{visionzip} keeps tokens with high encoder attention and merges the rest, FasterVLM~\cite{fastervlm} ranks tokens by class ([CLS]) attention, and VisPruner~\cite{vispruner} and DivPrune~\cite{divprune} add diversity criteria. The compressed visual representation can be reused across turns, but its retained content is fixed before the questions are processed. Information needed for later questions may therefore be discarded. Pruning after the vision encoder also leaves visual encoding computation unchanged.

\paragraph{Multi-turn KV-cache management and cache recomputation}
\label{sec:rw_kv}

KV-cache compression keeps only important entries to reduce memory and bandwidth~\cite{h2o,snapkv,kvzip}, and other methods distinguish retained KV entries from those selected for decoding~\cite{rocketkv}; MetaCompress~\cite{metacompress} learns a prompt-agnostic visual compression for multi-turn VQA. FastKV~\cite{fastkv} passes only selected tokens beyond an intermediate layer, as REFILL's first turn does. SparseVILA~\cite{sparsevila} prunes the pool by encoder salience and retrieves question-relevant KV entries during decoding; it separates cache retention from per-question KV selection, but the whole pool still passes through every LLM layer before the first answer. Token-recovery methods reintroduce previously skipped tokens during inference~\cite{catchup,swiftvlm,reroute}, and recomputation methods update cached states when the reused context changes~\cite{conduit,cacheblend,vlcache}. REFILL instead answers first from a subset and then completes the upper-layer cache of the whole pool under the original visual prefix, moving cache preparation off the critical path of the first answer.

\paragraph{Pixel-based visual token reduction}
\label{sec:rw_pixel}

Several methods use pixel-level cues to reduce visual tokens: patch variance or predictive coding before the encoder~\cite{vwt,pixelprune}, background-region removal~\cite{dockylin,indexpreserving}, or raw-image statistics combined with question-aware pruning~\cite{docprune,erase}. REFILL adjusts its pixel-variation threshold for image upscaling and retains neighboring regions without a learned predictor.

REFILL combines pixel-based pruning before visual encoding with post-answer visual KV-cache completion. It generates the first answer without first preparing the full-depth cache of the entire retained pool. Subsequent questions can then select different subsets from the completed cache, rather than reuse only the subset selected for the first question.

\section{REFILL: Answer First, Complete Later}
\label{sec:method}

\begin{figure}[!tbp]
\centering
\includegraphics[width=\linewidth]{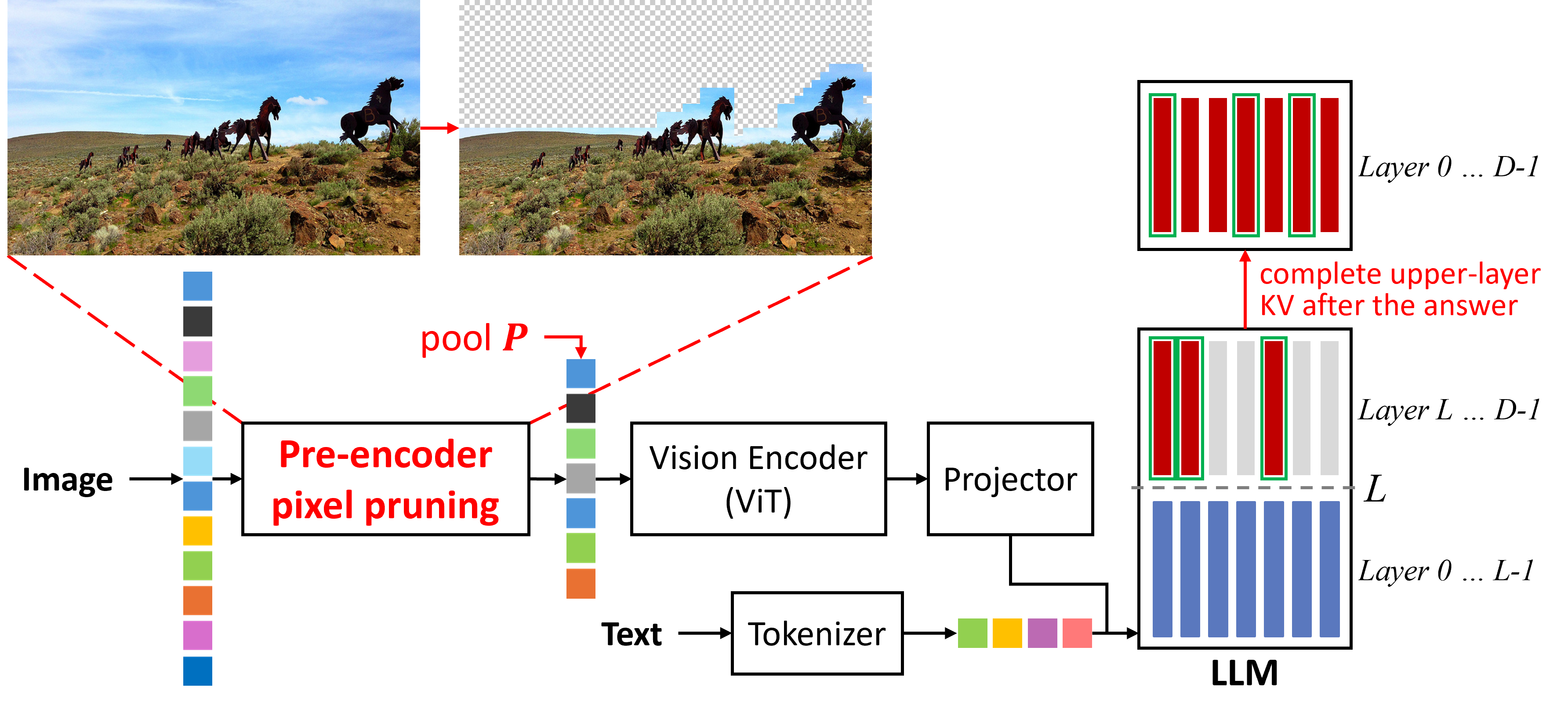}
\caption{Overview of REFILL.}
\label{fig:overview}
\end{figure}

\begin{figure}[!tbp]
\centering
\includegraphics[width=\linewidth]{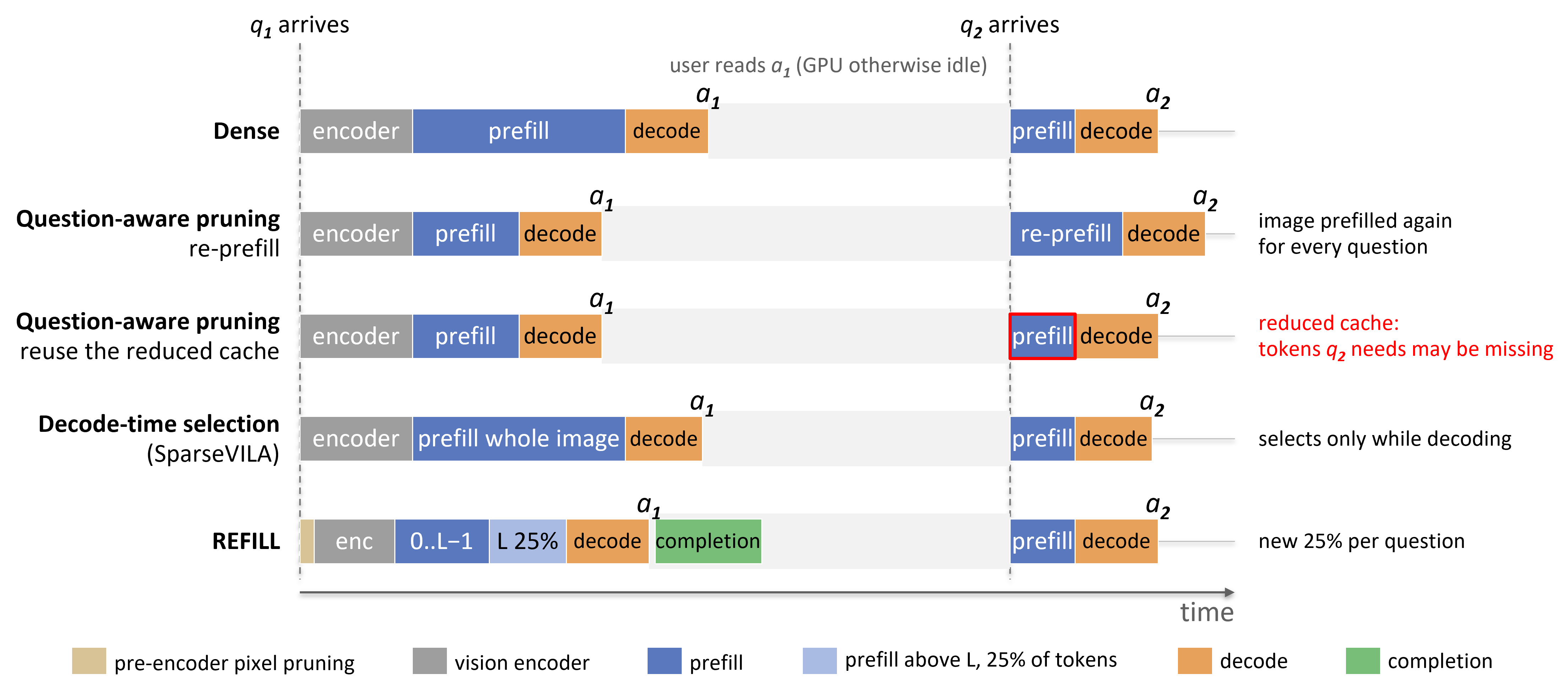}
\caption{Schedules for two questions about one image.}
\label{fig:schedule}
\end{figure}

REFILL first constructs a question-agnostic visual pool $P$ before visual encoding. It then generates the first answer from a question-specific subset and completes the reusable visual KV cache afterward (Fig.~\ref{fig:overview}). Subsequent questions select their own subsets from this cache. Fig.~\ref{fig:schedule} compares the resulting schedule with the existing approaches mentioned in the previous section.

Let $N$ denote the number of visual tokens before pruning and $D$ denote the total number of LLM layers. The layers are indexed from $0$ to $D-1$. REFILL selects first-turn visual tokens immediately before layer $L$, after processing the full pool through the first $L$ layers. Thus, the lower layers are $0,\dots,L-1$, and the upper layers are $L,\dots,D-1$, comprising $D-L$ layers. Let $q_1, q_2, \dots$ denote a sequence of questions asked about a single image. The pre-encoder stage retains image regions corresponding to a visual-token pool $P$, with $|P| \le N$. The token budget $k$ of every turn is then set by a fixed ratio $\rho$ of the original number of visual tokens:
\begin{equation*}
k = \min\big(\mathrm{round}(\rho N),\, |P|\big).
\end{equation*}
For InternVL, the $N$ tokens include the thumbnail tokens, which are always retained in $P$. During LLM token selection, the thumbnail and the tile tokens are ranked using the same relevance score.

\begin{figure*}[!tbp]
\centering
\includegraphics[width=\linewidth]{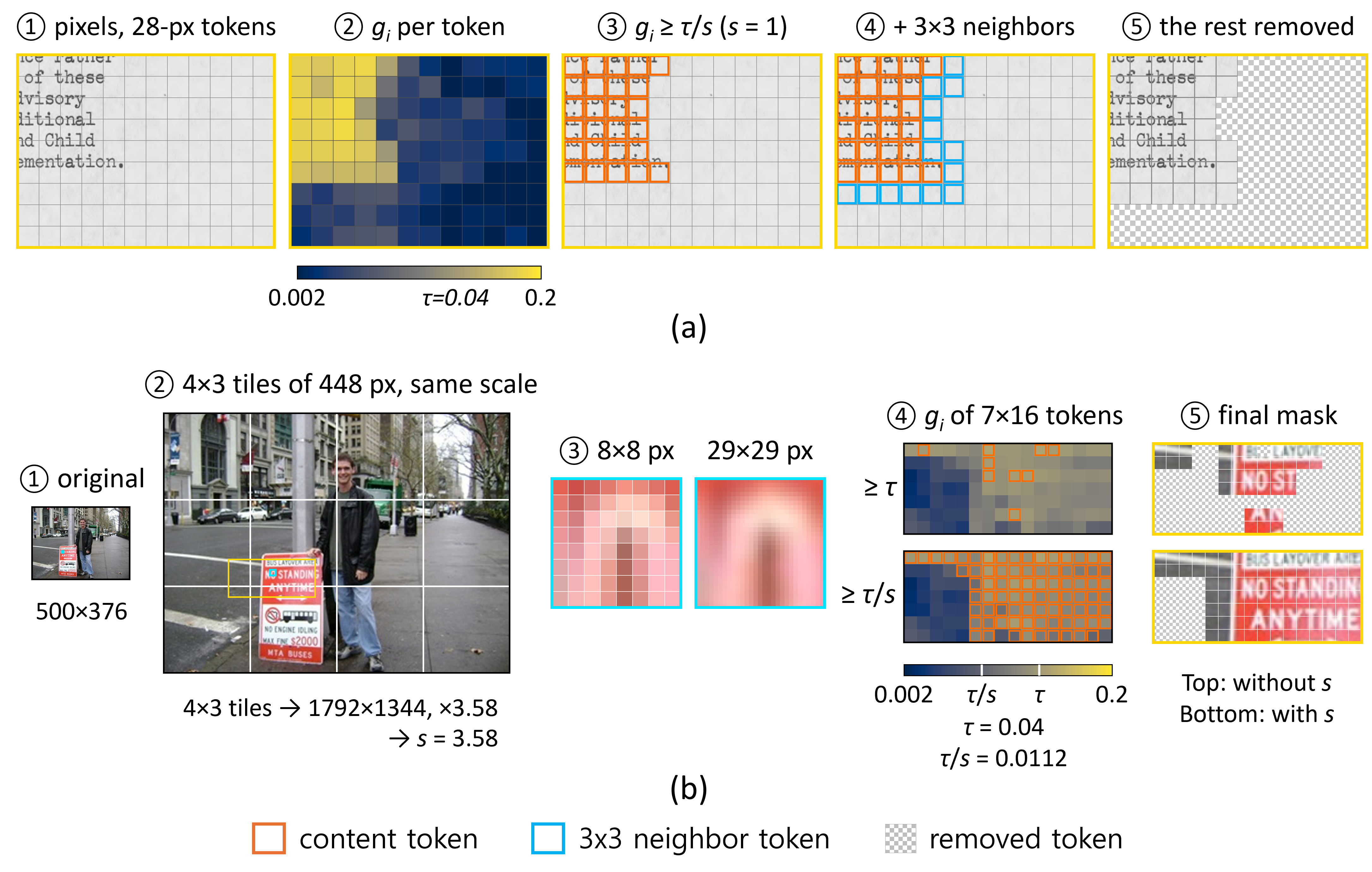}
\caption{Pre-encoder pixel rule: (a) a document page downscaled to the tile grid; (b) a small image upscaled by InternVL3's tiling.}
\label{fig:rule}
\end{figure*}
\subsection{Content-adaptive pixel pruning before the vision encoder}
\label{sec:rule}

REFILL constructs $P$ by removing low-variation regions before visual encoding, without a learned predictor. The visual-token retention ratio therefore varies with image content; on InternVL3, for example, the retained fraction ranges from 17.5\% to 100\% on DocVQA and from 37.1\% to 100\% on InfoVQA (Supplementary Fig.~S1).
A local pixel variation $g_i$ is computed for every $28\times28$-pixel region that corresponds to one visual token of the LLM (Fig.~\ref{fig:rule}(a), \textcircled{1}, \textcircled{2}). With $I \in [0,1]$ the mean of the RGB channels after resizing, before the model's input normalization, the mean absolute difference to the right and lower neighbors within each tile is
\begin{equation}
g_i = \frac{1}{|R_i|}\sum_{(x,y)\in R_i}\big(|I_{x+1,y}-I_{x,y}| + |I_{x,y+1}-I_{x,y}|\big).
\label{eq:variation}
\end{equation}
A region is selected when $g_i \ge \tau/s$, where $\tau$ is the pixel-variation threshold and $s$ is the resolution correction factor (Fig.~\ref{fig:rule}(a), \textcircled{3}).

The correction factor $s$ compensates for the upscaling of small images in the dynamic tiling of high-resolution VLMs. InternVL assigns a grid of up to twelve $448\times448$ tiles that matches the aspect ratio of the input (Fig.~\ref{fig:tokenization}). When a small $500\times376$ image is upscaled to a $4\times3$ grid ($1792\times1344$, about $3.58\times$), interpolation spreads intensity changes over more pixels and can reduce $g_i$ (Fig.~\ref{fig:rule}(b), \textcircled{3}, \textcircled{4}). We define the correction factor as
\begin{equation*}
s = \max\!\left(1, \sqrt{A_{\mathrm{tiles}}/A_{\mathrm{orig}}}\right),
\end{equation*}
where $A_{\mathrm{orig}}$ is the area of the original image and $A_{\mathrm{tiles}}$ is the total area of the tiles excluding the thumbnail. Without the correction, parts of the sign fall below $\tau$ and some of the meaningful text may be removed, whereas $\tau/s$ preserves the whole text region (Fig.~\ref{fig:rule}(b), \textcircled{4}, \textcircled{5}). When the input is downscaled, as for high-resolution documents, $s=1$ is applied so that the threshold is not raised and further content is not discarded (Fig.~\ref{fig:rule}(a)). 

To avoid breaking fine character strokes and object boundaries, the $3\times3$ neighboring tokens within the same tile are kept around each selected region (Fig.~\ref{fig:rule}(a), \textcircled{4}), and the remaining tokens are removed before they enter the vision encoder (Fig.~\ref{fig:rule}(a), \textcircled{5}). For InternVL, the thumbnail tile is always preserved, and pixel differences across tile boundaries are not counted. For Qwen2.5-VL, the same rule applies to the $28\times28$-pixel region of each merged token; patches from removed tokens are discarded before the encoder, and windowed attention is restricted to the remaining patches; here $A_{\mathrm{tiles}}$ is the area of the resized image.

\subsection{First-turn token selection}
\label{sec:first}

When the first question $q_1$ arrives (Fig.~\ref{fig:cache_completion}(a)), the sequence of the system prefix, the shared visual pool $P$, and $q_1$ is passed through the lower layers ($0,\dots,L-1$) of the LLM with the original token positions. This builds the lower-layer KV cache of every visual token in $P$ and computes attention scores for the first-turn selection.

To identify the visual tokens relevant to the question at each turn, we define an importance score based on cross-modal attention. Let $r$ be the last token of the input prompt and $a_{\ell,h}(i)$ the softmax attention weight that $r$ gives to visual key token $i$ in head $h$ of layer $\ell$. The per-layer token score normalized within the pool $P$ is
\begin{equation}
s_\ell(i) = \frac{\sum_h a_{\ell,h}(i)}{\sum_{j \in P}\sum_h a_{\ell,h}(j)}, \qquad i \in P.
\label{eq:score}
\end{equation}
The first turn ranks tokens using $S(i)=\frac{1}{L}\sum_{\ell=0}^{L-1}s_\ell(i)$. In our implementation, $r$ is the final token of the assistant prefix. On the latency path, we compute its scaled query--key logits separately from SDPA, apply the causal mask, and obtain attention weights using a float32 softmax over all keys. Scoring, top-$k$ selection, and KV gathering are included in the measured latency.

Before layer $L$, REFILL retains $k$ visual tokens with the highest $S(i)$ for upper-layer prefill and decoding (Fig.~\ref{fig:cache_completion}(a)); all text tokens are retained. During the first-turn decoding, the lower layers attend to the full pool $P$, whereas the upper layers attend only to the selected visual tokens.

For post-answer completion, REFILL stores the lower-layer ($0,\dots,L-1$) KV cache of all tokens in $P$, and the hidden states of the tokens in $P$ entering layer $L$. A smaller $L$ saves more first-turn computation but averages the score over fewer layers and lengthens completion; Section~\ref{sec:ablation} describes the choice of $L$.

\subsection{Post-answer upper-layer cache completion}
\label{sec:completion}
\begin{figure}[!tbp]
\centering
\includegraphics[width=\linewidth]{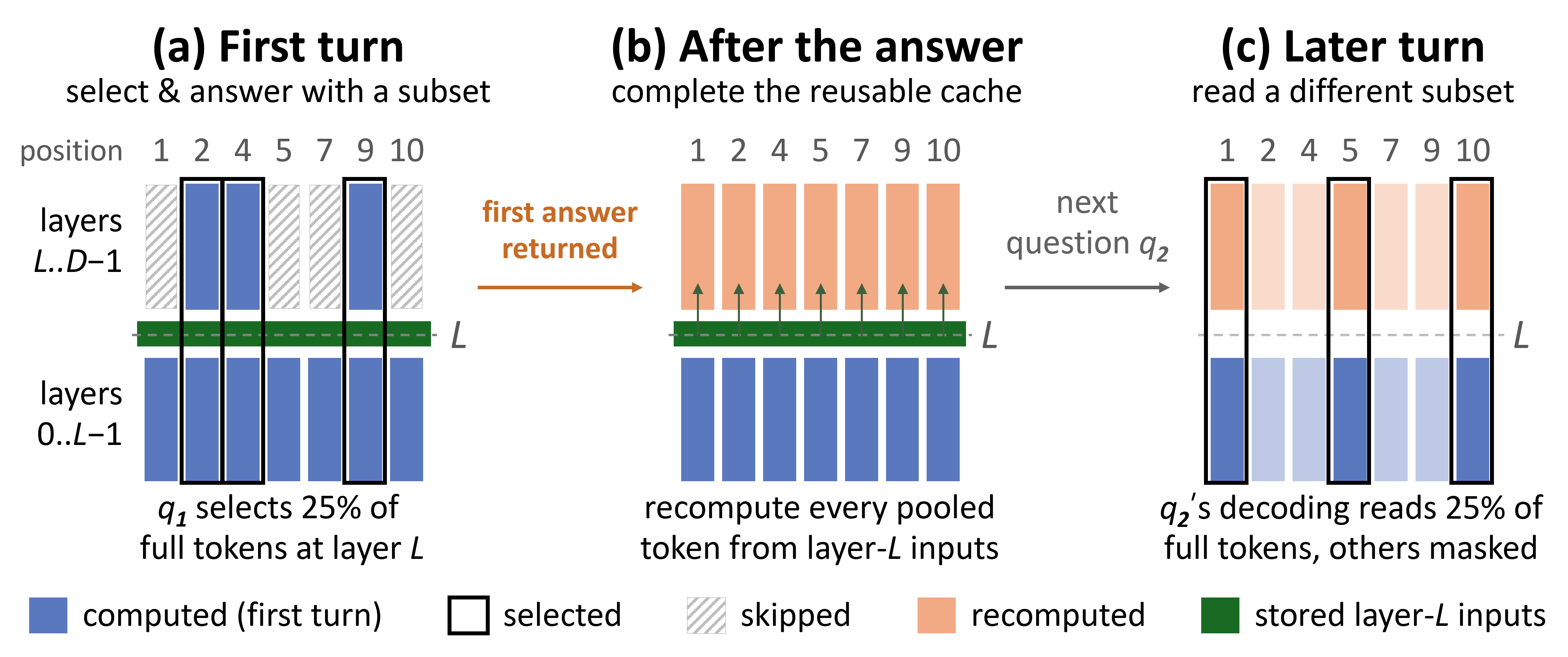}
\caption{Post-answer visual KV-cache completion and reuse for subsequent questions.}
\label{fig:cache_completion}
\end{figure}

After the first answer, the lower layers contain KV entries for all visual tokens in $P$, whereas the upper layers contain entries only for the tokens selected for the first question. As shown in Fig.~\ref{fig:cache_completion}(a), REFILL also retains the hidden states of all tokens in $P$ at the input to layer $L$ for subsequent cache completion. Later questions may require tokens outside the first-turn subset, so REFILL completes the upper-layer visual KV cache for the entire pool $P$.

To do so, REFILL processes the stored hidden states of all tokens in $P$ at the input to layer $L$ through layers $L,\dots,D-1$, using the original position indices and causal mask (Fig.~\ref{fig:cache_completion}(b)). The resulting visual KV entries replace the reduced upper-layer visual cache, including the entries for tokens selected for the first answer. The lower-layer visual KV cache remains unchanged. Subsequent questions can then select different subsets from $P$ using the completed cache (Fig.~\ref{fig:cache_completion}(c)).

Under causal attention in a decoder-only transformer, the visual pool tokens, placed after the fixed prefix and before the question, never attend to the question $q_1$ that follows. The hidden states of $P$ after the lower layers ($0,\dots,L-1$) are therefore identical to those of a prefill of the same fixed prefix and pool alone, regardless of the presence of $q_1$ or of pruning in the upper layers. Because the upper layers are then applied with the same position encoding and causal mask, the completed visual KV cache is, in exact arithmetic, identical to a full-depth prefill of the same fixed prefix and the whole shared pool $P$. This equivalence does not extend to the text KV states of the first question and answer, which were computed on the reduced visual context; their effect is examined in the accumulated-history experiments of Section~\ref{sec:dialog}. Section~\ref{sec:sched} reports a numerical check.

Completion adds one forward pass of $|P|$ tokens through the $D-L$ upper layers. It runs after the first answer and therefore does not increase TTFT or first-answer latency (REFILL row in Fig.~\ref{fig:schedule}). If the second question $q_2$ arrives before completion finishes, processing $q_2$ waits until completion finishes. Completion is performed only once per image. 

\paragraph{Approximate computation model} If the cost per token and per layer is approximated as uniform on a fixed shared visual pool $P$, the fraction of image-prefill computation that REFILL saves before the first answer is $\frac{D-L}{D}\cdot\frac{|P|-k}{|P|}$. Post-answer completion, in turn, propagates all $|P|$ tokens through the $D-L$ upper layers once, so the $k$ tokens selected in the first turn are computed once more in the upper layers. This approximation ignores the quadratic attention cost and the scoring overhead and does not predict latency exactly.

\subsection{Later-turn token selection}
\label{sec:later}

For each subsequent question $q_t$ ($t\ge2$), REFILL prefills the question against the full visual KV cache of $P$. It ranks visual tokens by $S_t(i)=\frac{1}{D}\sum_{\ell=0}^{D-1}s^{(t)}_\ell(i)$ and gathers the top-$k$ visual KV entries for decoding at every layer (Fig.~\ref{fig:cache_completion}(c)). Later turns average the scores over all $D$ layers because the question is prefilled through every layer on the completed cache, whereas the first turn must select at layer $L$ using only the layers computed so far. The full visual cache remains available for subsequent questions.
In the accumulated-history setting, the question and response KV entries of each turn are appended after the visual prefix and retained without pruning.

\subsection{Position indices}
\label{sec:positions}

REFILL preserves the original patch coordinates in the vision encoder and the original visual-token position indices in the LLM. Token selection changes the participating tokens without renumbering them (Fig.~\ref{fig:cache_completion}).
Consistent position indices ensure that cached keys and subsequent queries use compatible rotary position embedding (RoPE) rotations~\cite{roformer}. For Qwen2.5-VL, retained tokens preserve the temporal, height, and width M-RoPE indices of the full prompt, and text positions follow those used in \texttt{Dense Inference}. A consistently re-indexed sequence is also possible; REFILL uses the original indices throughout prefill, completion, and decoding. Section~\ref{sec:ablation} compares the two position policies.

\section{Analysis and evaluation}
\label{sec:exp}

This section evaluates REFILL in six parts. Section~\ref{sec:setup} describes the models, benchmarks, measurement and statistical protocol, and Section~\ref{sec:impl} the baseline implementations and parameter selection. Section~\ref{sec:published} compares REFILL with published pruning methods in accuracy and estimated multi-turn latency. Section~\ref{sec:sched} isolates the effect of post-answer completion on a shared visual pool and validates the completed cache. Section~\ref{sec:dialog} evaluates dialogs with accumulated history, and Section~\ref{sec:ablation} reports ablations of the pixel rule, the selection depth and the position policy.

\subsection{Experimental setup and evaluation protocol}
\label{sec:setup}

\paragraph{Models and evaluation protocols} We evaluated InternVL3-8B~\cite{internvl3}, 
InternVL3.5-8B~\cite{internvl35} and Qwen2.5-VL-7B~\cite{qwen25vl} on DocVQA~\cite{docvqa}, InfoVQA~\cite{infovqa}, ChartQA~\cite{chartqa}, TextVQA~\cite{textvqa}, GQA~\cite{gqa} and POPE~\cite{pope}. Metrics are ANLS for DocVQA and InfoVQA, relaxed accuracy for ChartQA, VQA accuracy for TextVQA, and exact match for GQA and POPE, all scaled by 100. The main evaluation treats questions independently, reusing only the visual cache.

\paragraph{Model settings} The visual-token cap is 3,328 for InternVL and 1,280 for Qwen2.5-VL, which downsamples high-resolution documents. Selection depth is $L=20$ for InternVL3 and Qwen2.5-VL and $L=26$ for InternVL3.5, a common ratio of about 70\% of model depth (Section~\ref{sec:ablation}). All turns use $\rho=0.25$; pixel thresholds are $\tau=0.04$ for InternVL and $\tau=0.03$ for Qwen2.5-VL.

\paragraph{Evaluation splits} From 150 images per task, the main split retains images with at most eight questions. The first question is evaluated as the first turn and the remaining questions as later turns without dialog history. The controlled schedule comparison in Section~\ref{sec:sched} uses 150 images per task with up to eight questions each.

\paragraph{Baselines and configurations} We compare against \texttt{Dense Inference}, FastV~\cite{fastv}, PyramidDrop~\cite{pyramiddrop}, VisionZip~\cite{visionzip} and SparseVILA~\cite{sparsevila}, using published and first-answer latency-matched settings. \texttt{Dense Inference} processes all $N$ visual tokens through every LLM layer
without pruning and retains their KV entries for decoding. Question-aware baselines are evaluated with re-prefill, which recomputes the visual context for each question, and with \texttt{Frozen Reuse}. We also use \texttt{Compute-All-First}, which processes the entire pool $P$ through all LLM layers before the first answer, as a control on the same pool.

\paragraph{Measurement} All the experiments were conducted using one NVIDIA RTX 5090 GPU with batch size 1. Accuracy evaluation used eager attention, in float32 for InternVL3 and Qwen2.5-VL, and in bfloat16 for InternVL3.5, whereas latency measurement used SDPA in bfloat16 on 40 images per task. First-answer latency includes visual encoding, prefill, token selection, and decoding through the final answer token, but excludes CPU preprocessing. The eight-turn wait equals first-answer latency plus seven times the median later-turn latency, assuming completion latency is fully hidden. The main latency evaluation limits answers to 32 tokens. Within each run, each stage is timed once per image, and three additional runs vary the method order.

\paragraph{Accuracy protocol} For REFILL, later-turn accuracy was evaluated using a full-depth reference visual cache of the same fixed prefix and pool. Six-task means assign equal weight to each task. Accuracy intervals use 2,000 bootstrap resamples of images with replacement, weighting questions equally within each task; for six-task means, each task is resampled separately. Statistical significance requires the 95\% confidence interval to exclude zero, without multiple-comparison correction.
\subsection{Baseline implementation and parameter selection}
\label{sec:impl}

\paragraph{Baseline implementations} SparseVILA has no public implementation, so we reimplemented it following the paper. At prefill, it keeps the tokens with high visual salience from the vision encoder at their original positions; a variant with contiguous position indices is reported in Supplementary Table~S1. As the visual salience score, we use the [CLS] attention of the penultimate block for InternVL and, for Qwen2.5-VL, the mean attention each token receives in vision block 7. During decoding, each question selects visual KV entries using attention scores. Published setting A keeps 55\% of the tokens at prefill and reads 5\% of them during decoding, and setting B uses 40\% and 25\%, respectively. FastV, PyramidDrop and VisionZip call the scoring and selection code of their official repositories unchanged. For each model, the tokens selected on three images matched those of the official functions.
FastV keeps 50\% at $K=2$, and PyramidDrop keeps 50\%, 25\% and 12.5\% of the image tokens at a quarter, half and three quarters of the depth. SparseVLM was excluded because its public code targets LLaVA-family models.

\paragraph{Time-matched settings} Settings whose first-turn latency is within 5\,ms of REFILL's were found for 48 of 54 method--model--task combinations. The remaining six are FastV on InternVL3.5 InfoVQA, GQA and POPE, PyramidDrop on InternVL3 and Qwen2.5-VL ChartQA, and VisionZip on InternVL3.5 POPE; for these we used the closest setting, which differs from REFILL by $-11.3$ to $+10.3$\,ms.

\paragraph{Parameter selection} Table~\ref{tab:selection_protocol} lists the data on which each setting was chosen. The selection splits contain 200 DocVQA, 200 InfoVQA, 80 ChartQA and 80 TextVQA images; two separate DocVQA tuning splits contain 162 and 169 images, and an InfoVQA tuning split 46 images. The later-turn budget of 25\% and the resolution correction were set after inspecting evaluation results, and the correction was re-checked on 248 GQA and 350 POPE images not used in previous evaluations. For the dialog evaluations, 50 selection dialogs each from SciGraphQA and VisDial were used.

% condensed for the journal text width; content from make_paper_assets.py (tab_selection_protocol)
\begin{table}[!tbp]
\centering
\footnotesize
\caption{Selection data for each setting.}
\label{tab:selection_protocol}
\begin{adjustbox}{max width=\linewidth}
\begin{tabular}{>{\raggedright\arraybackslash}p{0.34\linewidth}>{\raggedright\arraybackslash}p{0.58\linewidth}}
\toprule
Setting & Chosen on \\
\midrule
Pixel rule, $\tau=0.04$ (InternVL) & DocVQA tuning splits, variation .03/.04/.05 vs.\ background color; checked on held-out documents afterward \\
$3\times3$ neighbors, thumbnail kept & fixed before evaluation; $+0.4$ to $+1.3$ points vs.\ the same number of top-variation tokens on DocVQA tuning splits \\
Resolution correction $s$$^\dagger$ & GQA / POPE evaluation images; re-checked on unused images \\
First-turn budget 25\% & DocVQA / InfoVQA selection splits, 10--35\%  \\
Later-turn budget 40\% $\to$ 25\%$^\dagger$ & evaluation-set sensitivity \\
Selection layer $L$ = 20 / 26 / 20 & selection splits, $L$ sweep; about 70\% of the depth in every model \\
Pixel rule, $\tau=0.03$ (Qwen2.5-VL) & selection splits, 0.01--0.04 \\
Qwen scoring block 7 & OCR development split, blocks 7 / 15 / 23 / 31; used only by the VS-pool baseline \\
\bottomrule
\end{tabular}
\end{adjustbox}
\par\smallskip{\scriptsize $^{\dagger}$Set after inspecting evaluation results.}
\end{table}

\subsection{Overall comparison of multi-turn inference}
\label{sec:published}

REFILL achieves a first-answer speedup over \texttt{Dense Inference} by 1.42$\times$, 1.43$\times$ and 1.17$\times$ on InternVL3, InternVL3.5 and Qwen2.5-VL, and by 1.39--1.43$\times$ on InternVL and 1.16--1.17$\times$ on Qwen2.5-VL across the three additional runs, with six-task mean accuracy within 1.2 points on the first turns and 1.1 points on the later turns, although the later-turn losses reach 4.1 points on InternVL3 InfoVQA and 4.4 points on Qwen2.5-VL TextVQA (Table~\ref{tab:overview}). The estimated eight-turn speedups are smaller (1.12$\times$, 1.10$\times$ and 1.01$\times$) because later turns cost about as much as in \texttt{Dense Inference}.

\begin{figure*}[!tbp]
\centering
\includegraphics[width=\linewidth]{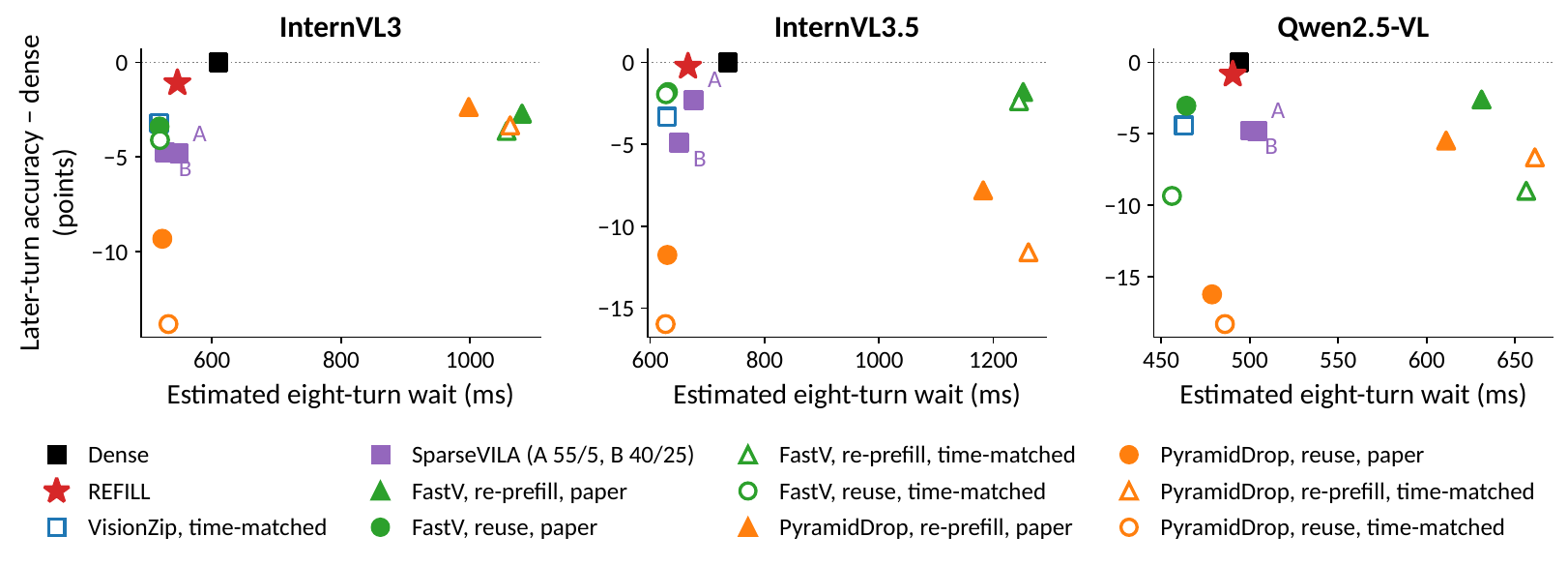}
\caption{Accuracy--latency trade-off of multi-turn inference methods.}
\label{fig:multiturn_methods}
\end{figure*}

\begin{table*}[!tbp]
\centering
\small
\caption{Multi-turn inference comparison on six benchmarks.}
\label{tab:overview}
\scriptsize\setlength{\tabcolsep}{2.5pt}
\begin{adjustbox}{max width=\linewidth}
\begin{tabular}{clcccccccccccccc}
\toprule
\multirow{2}{*}[-2.3ex]{\textbf{Model}} & \multirow{2}{*}[-2.3ex]{\textbf{Method}} & \multicolumn{4}{c}{\textbf{Visual tokens kept (\%)}} & \multicolumn{2}{c}{\textbf{Speedup ($\times$)}} & \textbf{\begin{tabular}[c]{@{}c@{}}First\\turn\end{tabular}} & \multicolumn{7}{c}{\textbf{Later-turn accuracy}} \\
\cmidrule(lr){3-6}\cmidrule(lr){7-8}\cmidrule(lr){9-9}\cmidrule(lr){10-16}
 &  & \textbf{ViT} & \textbf{\begin{tabular}[c]{@{}c@{}}Pre-\\fill\end{tabular}} & \textbf{\begin{tabular}[c]{@{}c@{}}From\\layer\end{tabular}} & \textbf{\begin{tabular}[c]{@{}c@{}}Decode\\\end{tabular}} & \textbf{First} & \textbf{8-turn} & \textbf{Mean} & \textbf{\begin{tabular}[c]{@{}c@{}}Doc\\VQA\end{tabular}} & \textbf{\begin{tabular}[c]{@{}c@{}}Info\\VQA\end{tabular}} & \textbf{\begin{tabular}[c]{@{}c@{}}Chart\\QA\end{tabular}} & \textbf{\begin{tabular}[c]{@{}c@{}}Text\\VQA\end{tabular}} & \textbf{GQA} & \textbf{POPE} & \textbf{Mean} \\
\midrule
\multirow{10}{*}{InternVL3} & Dense & 100.0 & 100.0 & -- & 100.0 & 1.00 & 1.00 & 84.9& 95.1 & 71.8 & 80.9 & 85.3 & 62.1 & 90.6 & 81.0 \\
 & FastV$^{\mathrm{R}}$ & 100.0 & 50.0 & 2 & 50.0 & 1.42 & 0.56 & 81.7& 91.3 & 61.7 & 79.2 & 85.1 & 62.1 & 90.1 & 78.3 \\
 & FastV$^{\mathrm{F}}$ & 100.0 & 50.0 & 2 & 50.0 & 1.42 & 1.18 & 81.7& 90.1 & 60.7 & 78.1 & 84.9 & 61.7 & 90.0 & 77.6 \\
 & PyramidDrop$^{\mathrm{R}}$ & 100.0 & 12.5 & 7/14/21 & 12.5 & 1.49 & 0.61 & 82.2& 90.9 & 61.4 & 81.4 & 85.8 & 61.9 & 90.2 & 78.6 \\
 & PyramidDrop$^{\mathrm{F}}$ & 100.0 & 12.5 & 7/14/21 & 12.5 & 1.49 & 1.17 & 82.2& 70.8 & 54.7 & 71.6 & 81.6 & 61.1 & 90.1 & 71.6 \\
 & VisionZip$^{\dagger}$ & 100.0 & 56.2 & 0 & 56.2 & 1.42 & 1.18 & 80.6& 88.0 & 70.2 & 73.8 & 83.1 & 61.3 & 90.1 & 77.8 \\
 & VisionZip (33\%) & 100.0 & 33.3 & 0 & 33.3 & 1.69 & 1.26 & 75.9& 83.5 & 52.2 & 73.8 & 82.0 & 60.8 & 89.1 & 73.6 \\
 & SparseVILA A & 100.0 & 55.0 & 0 & 2.7 & 1.41 & 1.11 & 80.2& 87.7 & 62.8 & 76.5 & 78.4 & 61.0 & 90.5 & 76.1 \\
 & SparseVILA B & 100.0 & 40.0 & 0 & 10.0 & 1.62 & 1.16 & 79.0& 89.5 & 56.9 & 77.6 & 84.0 & 60.0 & 89.3 & 76.2 \\
 & \textbf{REFILL} & \textbf{70.2} & \textbf{25.0} & \textbf{20} & \textbf{25.0} & \textbf{1.42} & \textbf{1.12} & \textbf{83.7}& \textbf{93.4} & \textbf{67.7} & \textbf{80.9} & \textbf{85.3} & \textbf{61.5} & \textbf{90.6} & \textbf{79.9} \\
\midrule
\multirow{10}{*}{InternVL3.5} & Dense & 100.0 & 100.0 & -- & 100.0 & 1.00 & 1.00 & 81.4& 92.1 & 72.3 & 80.3 & 81.6 & 63.1 & 88.1 & 79.6 \\
 & FastV$^{\mathrm{R}}$ & 100.0 & 50.0 & 2 & 50.0 & 1.41 & 0.59 & 79.3& 91.4 & 63.6 & 80.3 & 80.4 & 62.1 & 88.8 & 77.8 \\
 & FastV$^{\mathrm{F}}$ & 100.0 & 50.0 & 2 & 50.0 & 1.41 & 1.17 & 79.3& 91.0 & 63.6 & 78.7 & 82.2 & 62.2 & 89.0 & 77.8 \\
 & PyramidDrop$^{\mathrm{R}}$ & 100.0 & 12.5 & 9/18/27 & 12.5 & 1.49 & 0.62 & 75.3& 70.4 & 57.9 & 73.8 & 78.4 & 61.4 & 88.7 & 71.8 \\
 & PyramidDrop$^{\mathrm{F}}$ & 100.0 & 12.5 & 9/18/27 & 12.5 & 1.49 & 1.17 & 75.3& 61.7 & 47.6 & 72.1 & 75.8 & 61.1 & 88.7 & 67.8 \\
 & VisionZip$^{\dagger}$ & 100.0 & 54.7 & 0 & 54.7 & 1.40 & 1.17 & 77.7& 82.8 & 69.6 & 76.5 & 77.8 & 62.6 & 88.2 & 76.3 \\
 & VisionZip (33\%) & 100.0 & 33.3 & 0 & 33.3 & 1.73 & 1.28 & 72.9& 76.8 & 51.0 & 76.0 & 75.6 & 61.0 & 88.3 & 71.4 \\
 & SparseVILA A & 100.0 & 55.0 & 0 & 2.7 & 1.38 & 1.09 & 79.5& 88.0 & 69.5 & 79.2 & 76.2 & 62.6 & 88.2 & 77.3 \\
 & SparseVILA B & 100.0 & 40.0 & 0 & 10.0 & 1.55 & 1.13 & 78.0& 83.8 & 57.5 & 82.0 & 75.6 & 61.9 & 87.5 & 74.7 \\
 & \textbf{REFILL} & \textbf{70.2} & \textbf{25.0} & \textbf{26} & \textbf{25.0} & \textbf{1.43} & \textbf{1.10} & \textbf{81.4}& \textbf{92.2} & \textbf{74.2} & \textbf{78.7} & \textbf{80.7} & \textbf{61.9} & \textbf{88.3} & \textbf{79.3} \\
\midrule
\multirow{10}{*}{Qwen2.5-VL} & Dense & 100.0 & 100.0 & -- & 100.0 & 1.00 & 1.00 & 83.2& 96.3 & 75.1 & 79.2 & 84.2 & 60.0 & 88.1 & 80.5 \\
 & FastV$^{\mathrm{R}}$ & 100.0 & 50.0 & 2 & 50.0 & 1.20 & 0.78 & 81.0& 90.4 & 70.3 & 77.6 & 83.8 & 57.6 & 87.7 & 77.9 \\
 & FastV$^{\mathrm{F}}$ & 100.0 & 50.0 & 2 & 50.0 & 1.20 & 1.06 & 81.0& 90.0 & 69.0 & 77.0 & 83.8 & 57.1 & 87.8 & 77.5 \\
 & PyramidDrop$^{\mathrm{R}}$ & 100.0 & 12.4 & 7/14/21 & 12.4 & 1.21 & 0.81 & 80.3& 84.1 & 63.3 & 71.0 & 83.6 & 59.4 & 88.7 & 75.0 \\
 & PyramidDrop$^{\mathrm{F}}$ & 100.0 & 12.4 & 7/14/21 & 12.4 & 1.21 & 1.03 & 80.3& 59.4 & 49.6 & 58.5 & 78.9 & 53.0 & 86.2 & 64.3 \\
 & VisionZip$^{\dagger}$ & 100.0 & 48.3 & 0 & 48.3 & 1.17 & 1.07 & 78.0& 82.5 & 72.5 & 71.6 & 81.3 & 60.2 & 88.3 & 76.1 \\
 & VisionZip (33\%) & 100.0 & 33.3 & 0 & 33.3 & 1.27 & 1.09 & 75.5& 86.5 & 58.5 & 71.6 & 81.3 & 57.6 & 87.2 & 73.8 \\
 & SparseVILA A & 100.0 & 55.0 & 0 & 2.8 & 1.12 & 0.98 & 79.3& 83.9 & 67.5 & 74.9 & 79.6 & 59.9 & 88.5 & 75.7 \\
 & SparseVILA B & 100.0 & 40.0 & 0 & 10.0 & 1.14 & 0.99 & 78.0& 87.6 & 65.9 & 75.4 & 78.4 & 58.8 & 88.2 & 75.7 \\
 & \textbf{REFILL} & \textbf{77.4} & \textbf{25.0} & \textbf{20} & \textbf{25.0} & \textbf{1.17} & \textbf{1.01} & \textbf{83.0}& \textbf{95.4} & \textbf{74.1} & \textbf{80.3} & \textbf{79.8} & \textbf{60.7} & \textbf{87.6} & \textbf{79.6} \\
\bottomrule
\end{tabular}
\end{adjustbox}
\par\smallskip{\scriptsize R: re-prefill; F: Frozen Reuse; †: time-matched.}
\end{table*}

REFILL's later-turn accuracy is significantly higher than that of the corresponding baseline in all 33 baseline-configuration--model comparisons in Table~\ref{tab:multiturn_methods_abs}. In Fig.~\ref{fig:multiturn_methods}, none of the evaluated baseline configurations is both faster and more accurate than REFILL: \texttt{Frozen Reuse} shortens the eight-turn wait by 1--7\% but loses 1.6--17.5 points, and re-prefilling requires 1.8--2.0 times REFILL's estimated latency on InternVL and 1.25--1.35 times on Qwen2.5-VL. 

\providecommand{\cistack}[2]{\begin{tabular}[t]{@{}r@{}}#1\\[-2pt]{\scriptsize #2}\end{tabular}}
\begin{table}[!tbp]
\centering
\small
\caption{Paired comparison with published methods.}
\label{tab:multiturn_methods_abs}
\scriptsize\setlength{\tabcolsep}{3pt}
\begin{adjustbox}{max width=\linewidth}
\begin{tabular}{lcccccc}
\toprule
 & \multicolumn{2}{c}{InternVL3} & \multicolumn{2}{c}{InternVL3.5} & \multicolumn{2}{c}{Qwen2.5-VL} \\
\cmidrule(lr){2-3}\cmidrule(lr){4-5}\cmidrule(lr){6-7}
Method & Later $\Delta$acc. & 8-turn (ms) & Later $\Delta$acc. & 8-turn (ms) & Later $\Delta$acc. & 8-turn (ms) \\
\midrule
Dense & \cistack{$0.00$}{} & 610 & \cistack{$0.00$}{} & 736 & \cistack{$0.00$}{} & 494 \\
\textbf{REFILL} & \cistack{$-1.09$}{} & 547 & \cistack{$-0.25$}{} & 666 & \cistack{$-0.84$}{} & 490 \\
\midrule
VisionZip$^{\dagger}$ & \cistack{$-3.22$}{$+2.13$ [$+0.7$, $+3.6$]} & 518 & \cistack{$-3.32$}{$+3.07$ [$+1.6$, $+4.5$]} & 629 & \cistack{$-4.43$}{$+3.59$ [$+2.1$, $+5.1$]} & 463 \\
SparseVILA A & \cistack{$-4.83$}{$+3.74$ [$+2.5$, $+5.1$]} & 549 & \cistack{$-2.29$}{$+2.04$ [$+0.7$, $+3.4$]} & 676 & \cistack{$-4.78$}{$+3.94$ [$+2.4$, $+5.6$]} & 504 \\
SparseVILA B & \cistack{$-4.75$}{$+3.66$ [$+2.2$, $+5.1$]} & 527 & \cistack{$-4.89$}{$+4.63$ [$+3.2$, $+6.2$]} & 651 & \cistack{$-4.77$}{$+3.93$ [$+2.4$, $+5.5$]} & 501 \\
\midrule
FastV$^{\mathrm{R}}$ & \cistack{$-2.71$}{$+1.62$ [$+0.4$, $+2.8$]} & 1080 & \cistack{$-1.81$}{$+1.56$ [$+0.3$, $+2.9$]} & 1252 & \cistack{$-2.60$}{$+1.75$ [$+0.5$, $+3.1$]} & 631 \\
FastV$^{\mathrm{F}}$ & \cistack{$-3.40$}{$+2.31$ [$+1.2$, $+3.4$]} & 519 & \cistack{$-1.81$}{$+1.56$ [$+0.2$, $+2.9$]} & 631 & \cistack{$-3.04$}{$+2.20$ [$+0.9$, $+3.6$]} & 464 \\
FastV$^{\mathrm{R}\dagger}$ & \cistack{$-3.63$}{$+2.54$ [$+1.4$, $+3.8$]} & 1057 & \cistack{$-2.36$}{$+2.11$ [$+0.9$, $+3.3$]} & 1245 & \cistack{$-8.99$}{$+8.14$ [$+6.5$, $+9.8$]} & 656 \\
FastV$^{\mathrm{F}\dagger}$ & \cistack{$-4.11$}{$+3.02$ [$+1.9$, $+4.2$]} & 520 & \cistack{$-1.95$}{$+1.69$ [$+0.5$, $+2.9$]} & 628 & \cistack{$-9.34$}{$+8.50$ [$+6.8$, $+10.2$]} & 456 \\
\midrule
PyramidDrop$^{\mathrm{R}}$ & \cistack{$-2.36$}{$+1.27$ [$+0.2$, $+2.4$]} & 998 & \cistack{$-7.80$}{$+7.55$ [$+6.0$, $+9.1$]} & 1182 & \cistack{$-5.47$}{$+4.63$ [$+3.0$, $+6.4$]} & 611 \\
PyramidDrop$^{\mathrm{F}}$ & \cistack{$-9.34$}{$+8.25$ [$+6.6$, $+9.9$]} & 523 & \cistack{$-11.75$}{$+11.50$ [$+9.7$, $+13.3$]} & 630 & \cistack{$-16.23$}{$+15.39$ [$+13.4$, $+17.5$]} & 479 \\
PyramidDrop$^{\mathrm{R}\dagger}$ & \cistack{$-3.33$}{$+2.24$ [$+1.0$, $+3.5$]} & 1062 & \cistack{$-11.58$}{$+11.33$ [$+9.5$, $+13.1$]} & 1261 & \cistack{$-6.64$}{$+5.80$ [$+4.0$, $+7.5$]} & 661 \\
PyramidDrop$^{\mathrm{F}\dagger}$ & \cistack{$-13.85$}{$+12.76$ [$+10.7$, $+14.8$]} & 533 & \cistack{$-15.97$}{$+15.72$ [$+13.9$, $+17.5$]} & 627 & \cistack{$-18.31$}{$+17.47$ [$+15.5$, $+19.3$]} & 486 \\
\bottomrule
\end{tabular}
\end{adjustbox}
\par\smallskip{\scriptsize Top: method $-$ Dense Inference; bottom: REFILL $-$ method [95\% CI]. R: re-prefill; F: Frozen Reuse; †: time-matched.}
\end{table}

Other question-agnostic pruning methods lose more first-turn accuracy at a similar first-answer latency. At 55\% retention, FasterVLM, VisPruner and DivPrune differ from \texttt{Dense Inference} by $-1.3$ to $-5.4$ points on the first turn of InternVL3 and InternVL3.5, compared with $-1.0$ and $-0.1$ points for REFILL in the same evaluation (Supplementary Table~S4). Supplementary Tables~S2 and~S3 report per-task first- and later-turn accuracy, including pools selected by encoder visual salience instead of the pixel rule. On Qwen2.5-VL, REFILL with the pixel pool has 0.3--0.5 points lower six-task mean later-turn accuracy than \texttt{Compute-All-First} and SparseVILA with 70\% visual-salience pools, while reducing first-answer latency by 16--18\,ms.

\subsection{Effect of post-answer completion}
\label{sec:sched}

We compare REFILL with \texttt{Compute-All-First} and \texttt{Frozen Reuse} on the same pool $P$. The \texttt{Frozen Reuse} control uses REFILL's first-turn pruning configuration but omits post-answer completion.

\paragraph{First-answer latency} Compared with \texttt{Compute-All-First}, REFILL shortens first-answer latency by 1.4--12.8\% in all 12 InternVL model--task pairs. The lower bound of the 95\% interval of the accuracy difference exceeds $-1.0$ point in 10 of the 12 pairs, with exceptions on InternVL3 ChartQA and InternVL3.5 TextVQA (Table~\ref{tab:schedule}). On Qwen2.5-VL, the latency reduction is concentrated on the token-heavy document tasks DocVQA (8.0\%) and InfoVQA (7.6\%), and on InfoVQA, accuracy improves significantly by 0.71 points. First-answer latency increases by 1.9\% on ChartQA, 0.4\% on TextVQA, and 0.7\% on POPE.

\begin{table}[!tbp]
\centering
\small
\caption{REFILL versus Compute-All-First and Frozen Reuse.}
\label{tab:schedule}
\scriptsize\setlength{\tabcolsep}{3pt}
\begin{adjustbox}{max width=\linewidth}
\begin{tabular}{llccccc}
\toprule
 & & \multicolumn{2}{c}{vs.\ Compute-All-First} & vs.\ Frozen Reuse & & \\
\cmidrule(lr){3-4}\cmidrule(lr){5-5}
Model & Task & First resp.\ $\downarrow$ & First-turn $\Delta$acc. & Later-turn $\Delta$acc. & Compl.\ (ms) & GPU (+\%) \\
\midrule
 & DocVQA & 8.5\% & \cistack{$+0.05$}{[$-0.5$, $+0.7$]} & \cistack{$+5.98$}{[$+3.9$, $+8.3$]} & 41.1 & $+3.2$\% \\
 & InfoVQA & 9.9\% & \cistack{$+0.50$}{[$-0.5$, $+1.5$]} & \cistack{$+7.17$}{[$+4.0$, $+10.3$]} & 38.7 & $+2.8$\% \\
\grplabelC{InternVL3} & ChartQA & 4.5\% & \cistack{$-0.90$}{[$-2.10$, $+0.00$]} & \cistack{$+1.09$}{[$-1.1$, $+3.4$]} & 22.9 & $+6.2$\% \\
 & TextVQA & 8.5\% & \cistack{$+0.11$}{[$+0.00$, $+0.33$]} & \cistack{$+0.89$}{[$+0.00$, $+2.67$]} & 28.6 & $+7.3$\% \\
 & GQA & 9.8\% & \cistack{$-0.08$}{[$-0.7$, $+0.5$]} & \cistack{$-0.19$}{[$-1.0$, $+0.7$]} & 39.1 & $+4.5$\% \\
 & POPE & 12.8\% & \cistack{$+0.00$}{[$-0.3$, $+0.3$]} & \cistack{$-0.46$}{[$-0.9$, $-0.1$]} & 38.9 & $+4.2$\% \\
\midrule
 & DocVQA & 8.2\% & \cistack{$+0.04$}{[$-0.4$, $+0.5$]} & \cistack{$+0.81$}{[$-0.2$, $+1.9$]} & 48.9 & $+3.2$\% \\
 & InfoVQA & 9.5\% & \cistack{$-0.18$}{[$-0.9$, $+0.6$]} & \cistack{$+3.43$}{[$+1.3$, $+5.7$]} & 41.8 & $+3.7$\% \\
\grplabelC{InternVL3.5} & ChartQA & 1.4\% & \cistack{$+0.00$}{[$-0.9$, $+0.9$]} & \cistack{$-1.09$}{[$-2.81$, $+0.00$]} & 23.1 & $+6.2$\% \\
 & TextVQA & 10.3\% & \cistack{$-1.22$}{[$-3.0$, $+0.1$]} & \cistack{$+1.11$}{[$-1.3$, $+3.8$]} & 38.8 & $+8.5$\% \\
 & GQA & 11.6\% & \cistack{$+0.08$}{[$-0.5$, $+0.7$]} & \cistack{$+0.38$}{[$-0.6$, $+1.2$]} & 42.2 & $+3.5$\% \\
 & POPE & 10.3\% & \cistack{$+0.11$}{[$+0.00$, $+0.32$]} & \cistack{$+0.23$}{[$+0.00$, $+0.58$]} & 41.9 & $+4.5$\% \\
\midrule
 & DocVQA & 8.0\% & \cistack{$-0.21$}{[$-0.6$, $+0.1$]} & \cistack{$+22.07$}{[$+18.2$, $+26.0$]} & 23.7 & $+1.8$\% \\
 & InfoVQA & 7.6\% & \cistack{$+0.71$}{[$+0.1$, $+1.5$]} & \cistack{$+13.88$}{[$+10.1$, $+18.0$]} & 26.0 & $+3.0$\% \\
\grplabelC{Qwen2.5-VL} & ChartQA & -1.9\% & \cistack{$+0.00$}{[$-1.2$, $+1.2$]} & \cistack{$+8.74$}{[$+4.6$, $+13.3$]} & 12.3 & $+5.2$\% \\
 & TextVQA & -0.4\% & \cistack{$+0.00$}{[$+0.00$, $+0.00$]} & \cistack{$-0.89$}{[$-3.1$, $+0.9$]} & 17.9 & $+8.9$\% \\
 & GQA & 1.1\% & \cistack{$+0.33$}{[$-0.3$, $+1.0$]} & \cistack{$+1.81$}{[$+0.5$, $+3.2$]} & 13.0 & $+3.8$\% \\
 & POPE & -0.7\% & \cistack{$+0.00$}{[$+0.00$, $+0.00$]} & \cistack{$-0.12$}{[$-0.35$, $+0.00$]} & 12.5 & $+3.8$\% \\
\bottomrule
\end{tabular}
\end{adjustbox}
\par\smallskip{\scriptsize GPU (+\%): session GPU time relative to Compute-All-First.}
\end{table}

\paragraph{Later-turn accuracy and computational overhead} For later questions without dialog history, completion improves accuracy significantly over \texttt{Frozen Reuse} in 3 of 12 InternVL pairs and 4 of 6 Qwen2.5-VL pairs, mostly on documents and by up to 22.07 points on Qwen2.5-VL DocVQA; REFILL accuracy is significantly lower than \texttt{Frozen Reuse} only on InternVL3 POPE, by 0.46 points (Table~\ref{tab:schedule}). The additional GPU time required for completion is 23--49\,ms on InternVL and 12--26\,ms on Qwen2.5-VL, increasing total session GPU time by 2.8--8.5\% and 1.8--8.9\%, respectively. Table~\ref{tab:session} gives the estimated eight-turn wait of each schedule with completion hidden; re-prefilling requires 1.42--2.07 times REFILL's wait. If the user sends the second question immediately, without idle time, and completion runs on demand, the estimated eight-turn wait is 1.03--1.06 times that with hidden completion, about 3\% above \texttt{Compute-All-First} in these estimates. 
Temporary storage of the layer-$L$ hidden states until completion requires 7--16\,MB per image for InternVL and 2--7\,MB for Qwen2.5-VL averaged over tasks; the lower-layer KV cache of $P$ is already part of the reusable cache.

\paragraph{Validation of the completed cache} On one image per model--task pair, the completed cache was bitwise identical to the full-depth reference cache in 9 of 12 InternVL pairs and 5 of 6 Qwen2.5-VL pairs. In the remaining four pairs, per-layer relative $L_2$ differences were 0.02--0.07, and the largest per-layer value of $\max|\Delta|/\max|\mathrm{ref}|$ was 0.69. Recomputing from the same layer-$L$ input matched bit for bit, consistent with finite-precision differences arising when the image is prefilled with versus without the question. All answers generated from the completed cache matched those generated from the reference cache in this check. On the 40 images per task used for latency measurement, six-task mean accuracy differs by at most 0.6 points between the accuracy and latency paths for REFILL and \texttt{Dense Inference}, and all corresponding confidence intervals include zero; REFILL uses the actual completed cache in this latency-path evaluation.

\begin{table}[!tbp]
\centering\linespread{1}\selectfont
\small
\caption{Estimated eight-turn wait by schedule.}
\label{tab:session}
\scriptsize\setlength{\tabcolsep}{3pt}
\begin{adjustbox}{max width=\linewidth}
\begin{tabular}{clcccccc}
\toprule
Model & Schedule & First (ms) & Later (ms) & Compl. (ms) & 8-turn wait (ms, $\times$REFILL) & First $\Delta$acc. & Later $\Delta$acc. \\
\midrule
& Dense Inference& 236 & 54 & -- & 612 (1.12$\times$) & $0.00$ & $0.00$ \\
 & Compute-All-First & 182 & 55 & -- & 566 (1.03$\times$) & $-1.28$ & $-1.09$ \\
InternVL3 & Re-prefill & 166 & 138 & -- & 1135 (2.07$\times$) & $-1.17$ & $-1.02$ \\
 & Frozen Reuse & 166 & 51 & -- & 520 (0.95$\times$) & $-1.17$ & $-2.78$ \\
 & \textbf{REFILL} & 166 & 55 & 34 & 549 (1.00$\times$) & $-1.17$ & $-1.09$ \\
\midrule
& Dense Inference& 275 & 66 & -- & 739 (1.10$\times$) & $0.00$ & $0.00$ \\
 & Compute-All-First & 209 & 69 & -- & 689 (1.03$\times$) & $+0.18$ & $-0.25$ \\
InternVL3.5 & Re-prefill & 191 & 161 & -- & 1320 (1.97$\times$) & $-0.01$ & $-0.21$ \\
 & Frozen Reuse & 191 & 63 & -- & 630 (0.94$\times$) & $-0.01$ & $-0.70$ \\
 & \textbf{REFILL} & 191 & 68 & 39 & 669 (1.00$\times$) & $-0.01$ & $-0.25$ \\
\midrule
& Dense Inference & 146 & 50 & -- & 496 (1.01$\times$) & $0.00$ & $0.00$ \\
 & Compute-All-First & 130 & 52 & -- & 497 (1.01$\times$) & $-0.04$ & $-0.84$ \\
Qwen2.5-VL & Re-prefill & 124 & 82 & -- & 698 (1.42$\times$) & $-0.13$ & $-0.57$ \\
 & Frozen Reuse & 124 & 50 & -- & 475 (0.96$\times$) & $-0.13$ & $-8.12$ \\
 & \textbf{REFILL} & 124 & 53 & 17 & 493 (1.00$\times$) & $-0.13$ & $-0.84$ \\
\bottomrule
\end{tabular}
\end{adjustbox}
\end{table}

\subsection{Evaluation with accumulated dialog history}
\label{sec:dialog}

We evaluated three models with accumulated history, appending each question and model response to the KV cache. For VisDial, each response is the highest-ranked answer candidate rather than a generated answer. For REFILL in this accuracy evaluation, we replace only the visual KV entries with the full-depth reference cache; the first-turn text KV states are retained unchanged. We also compare a variant that recomputes the first turn's text KV states on top of the completed visual cache (\texttt{REFILL+recompute}). VisDial reports mean reciprocal rank (MRR) over 100 candidates, and SciGraphQA reports CIDEr-D~\cite{cider}, both scaled by 100.

In document dialogs, the questions of an image are asked in dataset order (up to eight), and turns $t\ge2$ are scored (471 DocVQA and 594 InfoVQA questions). VisDial uses 300 dialogs of ten rounds, scores each candidate by its length-normalized log-likelihood, and uses the top-ranked candidate as the model's own history. SciGraphQA uses 200 graphs, the first four turns, answers of up to 192 tokens, and CIDEr-D from pycocoevalcap.

In high-resolution document dialogs (DocVQA, InfoVQA), completion improves later-turn accuracy over \texttt{Frozen Reuse} significantly in five of six model--task pairs, by 3.4--8.0 points on InternVL and by 22.1 and 15.2 points on Qwen2.5-VL DocVQA and InfoVQA (Table~\ref{tab:dialog}). For these document-dialog pairs, the difference from \texttt{Compute-All-First} is within 0.2 points. \texttt{REFILL+recompute} does not differ significantly from REFILL, indicating that the first-turn text KV states computed on the reduced context have no measurable effect on later answers in these evaluations.
In contrast, the benefit of completion is limited both on VisDial~\cite{visdial}, a ten-round general visual dialog benchmark, and on SciGraphQA~\cite{scigraphqa}, a dialog benchmark on scientific graphs. With model responses as history, the gain over \texttt{Frozen Reuse} on VisDial is at most 0.21 points.
On SciGraphQA, only Qwen2.5-VL shows a statistically significant gain of 1.30 CIDEr-D points (Table~\ref{tab:dialog}). With ground-truth dialog history instead, REFILL improves VisDial MRR over \texttt{Frozen Reuse} by 0.16 and 0.08 points on InternVL3 and InternVL3.5, respectively, neither statistically significant, and by a statistically significant 0.61 points on Qwen2.5-VL; for Qwen2.5-VL, scoring the same prompts without KV caching produced identical candidate rankings. The effect of completion therefore varies across the evaluated dialog tasks.

\begin{table}[!tbp]
\centering
\caption{Multi-turn dialog evaluation with accumulated conversation history.}
\label{tab:dialog}
\scriptsize\setlength{\tabcolsep}{3.5pt}
\begin{tabular}{llcccccc}
\toprule
Benchmark & Model & \shortstack{Dense\\Inference} & \shortstack{Compute-\\All-First} & \shortstack{Frozen\\Reuse} & \shortstack{REFILL+\\recompute} & REFILL & \shortstack{REFILL-Frozen Reuse\\{[95\% CI]}} \\
\midrule
DocVQA & InternVL3 & 95.3 & 94.7 & 88.2 & 95.0 & 94.8 & \cistack{$+6.53$}{[$+4.4$, $+8.9$]} \\
(ANLS) & InternVL3.5 & 94.9 & 94.9 & 93.6 & 94.9 & 94.7 & \cistack{$+1.10$}{[$-0.1$, $+2.4$]} \\
 & Qwen2.5-VL & 97.0 & 96.3 & 74.2 & 96.3 & 96.3 & \cistack{$+22.11$}{[$+18.1$, $+26.0$]} \\
\addlinespace
InfoVQA & InternVL3 & 74.6 & 74.0 & 66.2 & 74.2 & 74.2 & \cistack{$+7.98$}{[$+4.9$, $+11.2$]} \\
(ANLS) & InternVL3.5 & 75.7 & 75.0 & 71.4 & 75.0 & 74.8 & \cistack{$+3.41$}{[$+1.3$, $+5.6$]} \\
 & Qwen2.5-VL & 78.9 & 78.9 & 63.5 & 79.0 & 78.8 & \cistack{$+15.22$}{[$+11.7$, $+19.0$]} \\
\midrule
VisDial & InternVL3 & 53.9 & 53.7 & 53.6 & 53.7 & 53.8 & \cistack{$+0.21$}{[$+0.1$, $+0.4$]} \\
(MRR) & InternVL3.5 & 51.1 & 50.6 & 50.6 & 50.9 & 50.6 & \cistack{$-0.03$}{[$-0.3$, $+0.2$]} \\
 & Qwen2.5-VL & 13.6 & 12.9 & 12.8 & 12.9 & 12.9 & \cistack{$+0.12$}{[$-0.1$, $+0.4$]} \\
\addlinespace
SciGraphQA & InternVL3 & 10.7 & 11.6 & 10.9 & 11.7 & 12.0 & \cistack{$+1.03$}{[$-0.8$, $+3.1$]} \\
(CIDEr) & InternVL3.5 & 4.3 & 5.4 & 5.5 & 5.5 & 5.3 & \cistack{$-0.23$}{[$-1.2$, $+0.7$]} \\
 & Qwen2.5-VL & 3.1 & 2.5 & 2.4 & 3.4 & 3.7 & \cistack{$+1.30$}{[$+0.2$, $+2.6$]} \\
\bottomrule
\end{tabular}
\par\smallskip{\scriptsize Document dialogs score turns $t\ge2$; VisDial and SciGraphQA score all turns.}
\end{table}

\subsection{Ablation study}
\label{sec:ablation}
\paragraph{Contribution of the components} On InternVL3 and InternVL3.5, pixel pruning alone and layer-$L$ selection without pixel pruning achieve first-answer speedups of 1.28--1.30$\times$ and 1.13--1.14$\times$, respectively. Combining the two increases the speedup to 1.41--1.43$\times$ (Table~\ref{tab:components}). Compared with layer-$L$ selection without pixel pruning, REFILL reduces completion latency by 27--28\%. For all configurations in the table, six-task mean accuracy differs from \texttt{Dense Inference} by less than 1.5 points for both the first and the later turns.

\begin{table}[!tbp]
\centering
\small
\caption{Ablation of REFILL's components on InternVL3 and InternVL3.5 (six-task means).}
\label{tab:components}
\scriptsize\setlength{\tabcolsep}{3pt}
\begin{adjustbox}{max width=\linewidth}
\begin{tabular}{llcccc}
\toprule
\textbf{Model} & \textbf{Configuration} & \textbf{First answer ($\times$)} & \textbf{First $\Delta$acc.} & \textbf{Later $\Delta$acc.} & \textbf{Completion (ms)} \\
\midrule
\multirow{4}{*}{InternVL3} & Pixel pool only & 1.28 & $-1.28$ & $-1.04$ & -- \\
 & No pixel pruning & 1.14 & $-0.28$ & $+0.00$ & 47.6 \\
 & \textbf{REFILL} & \textbf{1.41} & $\mathbf{-1.17}$ & $\mathbf{-1.09}$ & \textbf{34.6} \\
 & No resolution correction ($s=1$) & 1.56 & $-1.38$ & $-1.30$ & 29.5 \\
\midrule
\multirow{4}{*}{InternVL3.5} & Pixel pool only & 1.30 & $+0.18$ & $+0.03$ & -- \\
 & No pixel pruning & 1.13 & $+0.19$ & $-0.03$ & 54.9 \\
 & \textbf{REFILL} & \textbf{1.43} & $\mathbf{-0.01}$ & $\mathbf{-0.25}$ & \textbf{39.3} \\
 & No resolution correction ($s=1$) & 1.56 & $-0.87$ & $-0.72$ & 34.2 \\
\bottomrule
\end{tabular}
\end{adjustbox}
\par\smallskip{\scriptsize No-correction row timed in a separate run.}
\end{table}

\begin{figure*}[!tbp]
\centering
\includegraphics[width=\linewidth]{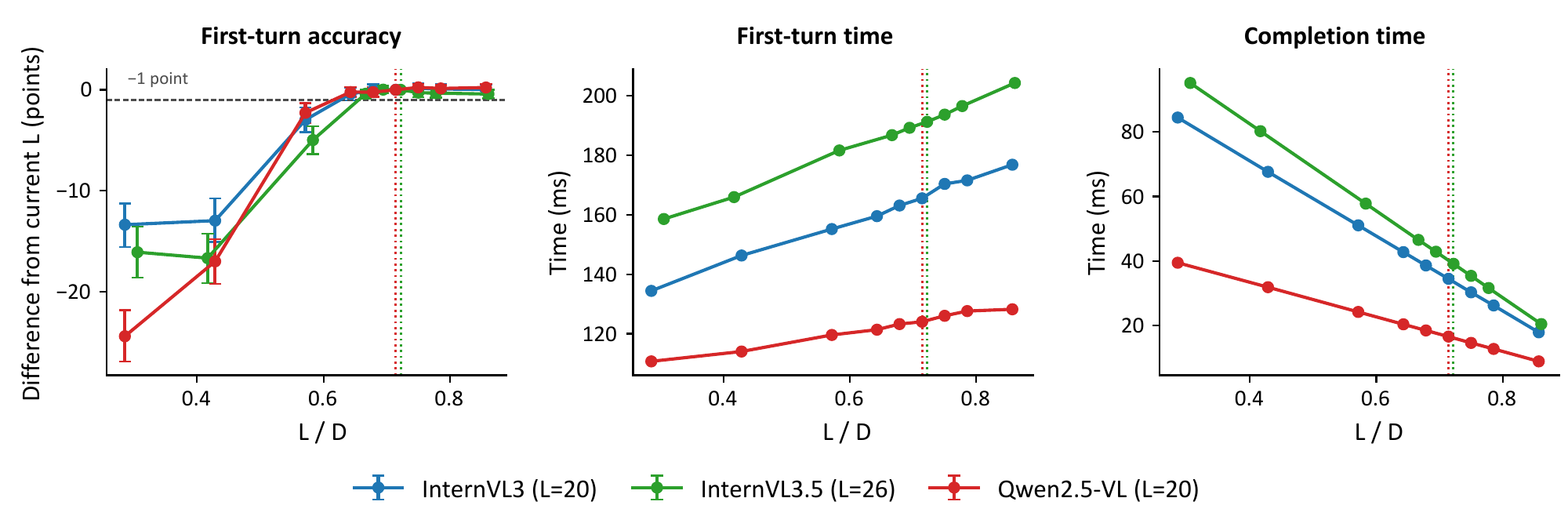}
\caption{Effect of the selection layer $L$ on first-turn accuracy, first-turn time, and completion time.}
\label{fig:lsweep}
\end{figure*}

\paragraph{Choice of the selection depth $L$} We place the selection at a common depth ratio of about 70\% ($L/D=20/28$ for InternVL3 and Qwen2.5-VL and $26/36$ for InternVL3.5). Fig.~\ref{fig:lsweep} sweeps $L$, measuring first-turn accuracy on 460 selection-split images and latency on 40 images per task. Around this depth, first-turn accuracy varies by at most 0.4 points across the nearby evaluated depths. Moving $L$ one or two layers earlier saves only 2.4--4.5\,ms of first-answer latency and lengthens completion by 3.8--7.4\,ms, while moving the selection to 58\% of the depth or earlier lowers first-turn accuracy by 2.3--24 points.

\paragraph{Neighbor preservation and resolution correction} Disabling $3\times3$ neighbor preservation reduces the mean visual-token retention ratio from 71\% to 48\%, but lowers the accuracy of InternVL by 3.3--4.6 points. Disabling resolution correction increases first-answer speedup to 1.56$\times$ on both InternVL models at the cost of lower mean accuracy (Table~\ref{tab:components}). Resolution correction improves six-task mean all-turn accuracy on InternVL3.5 by 0.69 points (95\% CI: 0.1--1.3). The six-task mean first-turn improvements are not statistically significant for either InternVL model.

Table~\ref{tab:nos_appendix} reports per-task results with and without the correction. On the main evaluation split with InternVL, the correction is active ($s>1$) for 10.7\% of DocVQA and 32.0\% of InfoVQA images and for more than 95\% of ChartQA, TextVQA, GQA and POPE images. For the evaluated Qwen2.5-VL inputs, $s$ does not exceed 1.04, so the correction changes the threshold only slightly. Across all turns, the correction increases six-task mean accuracy by 0.16 points on InternVL3, which is not statistically significant, and no task shows a statistically significant decrease in all-turn accuracy. Extending the correction to downscaled inputs lowers InfoVQA accuracy by 3.0--3.7 points, supporting the restriction to upscaled inputs.

\providecommand{\cistack}[2]{\begin{tabular}[t]{@{}r@{}}#1\\[-2pt]{\scriptsize #2}\end{tabular}}
\begin{table}[!tbp]
\centering
\small
\caption{Effect of the resolution correction.}
\label{tab:nos_appendix}
\scriptsize\setlength{\tabcolsep}{3pt}
\begin{adjustbox}{max width=\linewidth}
\begin{tabular}{llccccc}
\toprule
\textbf{Model} & \textbf{Task} & \textbf{Pool (\%)} & \textbf{First $\Delta$acc.} & \textbf{Later $\Delta$acc.} & \textbf{All turns $\Delta$acc.} & \textbf{First answer ($\times$)} \\
\midrule
 & DocVQA & 60 / 59 & \cistack{$-0.08$}{[$-0.25$, $+0.00$]} & \cistack{$-0.35$}{[$-0.98$, $+0.00$]} & \cistack{$-0.28$}{[$-0.73$, $+0.00$]} & 1.59 / 1.60 \\
 & InfoVQA & 83 / 82 & \cistack{$+0.00$}{[$-3.0$, $+3.0$]} & \cistack{$+0.66$}{[$-0.3$, $+2.0$]} & \cistack{$+0.47$}{[$-0.7$, $+1.7$]} & 1.32 / 1.34 \\
\grplabelC{InternVL3} & ChartQA & 54 / 45 & \cistack{$+0.67$}{[$+0.00$, $+2.00$]} & \cistack{$+0.00$}{[$-2.9$, $+3.1$]} & \cistack{$+0.30$}{[$-1.5$, $+2.1$]} & 1.63 / 1.81 \\
 & TextVQA & 62 / 50 & \cistack{$-0.00$}{[$-2.0$, $+2.0$]} & \cistack{$+1.33$}{[$-0.9$, $+3.8$]} & \cistack{$+0.67$}{[$-1.0$, $+2.3$]} & 1.54 / 1.69 \\
 & GQA & 83 / 59 & \cistack{$-0.69$}{[$-2.8$, $+1.4$]} & \cistack{$-0.99$}{[$-2.3$, $+0.2$]} & \cistack{$-0.96$}{[$-2.1$, $+0.1$]} & 1.25 / 1.43 \\
 & POPE & 80 / 55 & \cistack{$+1.33$}{[$-1.3$, $+4.0$]} & \cistack{$+0.63$}{[$-0.1$, $+1.4$]} & \cistack{$+0.74$}{[$+0.3$, $+1.3$]} & 1.18 / 1.60 \\
\midrule
 & Six-task mean & -- & \cistack{$+0.20$}{[$-0.6$, $+1.0$]} & \cistack{$+0.21$}{[$-0.5$, $+0.9$]} & \cistack{$+0.16$}{[$-0.3$, $+0.6$]} & 1.42 / 1.56 \\
\midrule
 & DocVQA & 60 / 59 & \cistack{$+0.00$}{[$+0.00$, $+0.00$]} & \cistack{$+0.23$}{[$+0.00$, $+0.73$]} & \cistack{$+0.17$}{[$+0.00$, $+0.55$]} & 1.58 / 1.59 \\
 & InfoVQA & 83 / 82 & \cistack{$+1.52$}{[$+0.00$, $+4.04$]} & \cistack{$-0.21$}{[$-1.5$, $+1.0$]} & \cistack{$+0.30$}{[$-0.7$, $+1.5$]} & 1.35 / 1.35 \\
\grplabelC{InternVL3.5} & ChartQA & 54 / 45 & \cistack{$+2.67$}{[$+0.00$, $+6.00$]} & \cistack{$+1.09$}{[$-2.4$, $+4.8$]} & \cistack{$+1.80$}{[$-0.3$, $+4.0$]} & 1.73 / 1.79 \\
 & TextVQA & 62 / 50 & \cistack{$+0.89$}{[$-1.3$, $+3.3$]} & \cistack{$+0.00$}{[$-2.2$, $+2.2$]} & \cistack{$+0.44$}{[$-1.1$, $+2.1$]} & 1.52 / 1.76 \\
 & GQA & 83 / 59 & \cistack{$+1.39$}{[$-2.1$, $+4.9$]} & \cistack{$+0.79$}{[$-0.4$, $+2.0$]} & \cistack{$+0.87$}{[$-0.3$, $+2.1$]} & 1.18 / 1.36 \\
 & POPE & 80 / 55 & \cistack{$-1.33$}{[$-4.7$, $+2.0$]} & \cistack{$+0.88$}{[$-0.3$, $+2.0$]} & \cistack{$+0.53$}{[$-0.5$, $+1.6$]} & 1.24 / 1.62 \\
\midrule
 & Six-task mean & -- & \cistack{$+0.85$}{[$-0.2$, $+1.9$]} & \cistack{$+0.46$}{[$-0.3$, $+1.3$]} & \cistack{$+0.69$}{[$+0.1$, $+1.3$]} & 1.43 / 1.56 \\
\bottomrule
\end{tabular}
\end{adjustbox}
{\footnotesize
Pool, speedup: with / without correction; $\Delta$acc.: with $-$ without.\par}
\end{table}

\paragraph{Pruning placement} Compared with pruning the corresponding visual tokens after the vision encoder, removing patches before it yields significant accuracy differences in 8 of 72 unadjusted comparisons (4 increases and 4 decreases; Supplementary Table~S5) and reduces first-answer latency by up to 19\,ms. The retained positions are matched in this comparison, but the visual features can differ because the encoder receives different inputs.

\paragraph{Position indices} Table~\ref{tab:position_abs} compares retaining the original LLM position indices with assigning contiguous indices to retained tokens; the two configurations differ only in their LLM position indices. Keeping the original positions gave significantly higher accuracy in 5 of 16 comparisons, all on InternVL3.5, and re-indexing did not yield a statistically significant improvement in any evaluated comparison. The largest difference appeared on InternVL3.5 DocVQA; we did not determine its cause. This controlled comparison covers only InternVL3 and InternVL3.5.

\providecommand{\cistack}[2]{\begin{tabular}[t]{@{}r@{}}#1\\[-2pt]{\scriptsize #2}\end{tabular}}
\begin{table}[!tbp]
\centering
\small
\caption{Effect of LLM position re-indexing.}
\label{tab:position_abs}
\scriptsize\setlength{\tabcolsep}{3pt}
\begin{adjustbox}{max width=\linewidth}
\begin{tabular}{llcccccccc}
\toprule
 & & \multicolumn{4}{c}{First turn (whole pool)} & \multicolumn{4}{c}{Later turns (25\%)} \\ \cmidrule(lr){3-6}\cmidrule(lr){7-10}
Model & Task & Dense & Original & Re-indexed & $\Delta$ & Dense & Original & Re-indexed & $\Delta$ \\
\midrule
 & DocVQA & 95.3 & 94.0 & 94.2 & \cistack{$-0.14$}{[$-1.0$, $+0.7$]} & 95.3 & 93.6 & 94.2 & \cistack{$-0.65$}{[$-1.5$, $+0.2$]} \\
\grplabelC{InternVL3}& InfoVQA & 75.6 & 73.2 & 73.2 & \cistack{$-0.04$}{[$-1.4$, $+1.4$]} & 75.6 & 73.2 & 73.2 & \cistack{$-0.03$}{[$-1.4$, $+1.3$]} \\
 & ChartQA & 85.0 & 85.0 & 85.3 & \cistack{$-0.30$}{[$-1.5$, $+0.9$]} & 85.0 & 84.7 & 85.6 & \cistack{$-0.90$}{[$-2.2$, $+0.3$]} \\
 & TextVQA & 86.1 & 85.8 & 86.0 & \cistack{$-0.22$}{[$-0.9$, $+0.4$]} & 86.1 & 86.2 & 85.8 & \cistack{$+0.44$}{[$-0.4$, $+1.6$]} \\
\midrule
 & DocVQA & 93.1 & 93.5 & 79.2 & \cistack{$+14.34$}{[$+11.3$, $+17.5$]} & 93.1 & 93.2 & 79.6 & \cistack{$+13.62$}{[$+10.5$, $+16.9$]} \\
\grplabelC{InternVL3.5}& InfoVQA & 75.0 & 75.9 & 73.0 & \cistack{$+2.95$}{[$+0.8$, $+5.2$]} & 75.0 & 75.8 & 72.4 & \cistack{$+3.41$}{[$+1.3$, $+5.6$]} \\
 & ChartQA & 84.4 & 82.9 & 81.4 & \cistack{$+1.50$}{[$-1.8$, $+5.3$]} & 84.4 & 83.2 & 82.0 & \cistack{$+1.20$}{[$-2.2$, $+5.3$]} \\
 & TextVQA & 80.6 & 81.1 & 78.7 & \cistack{$+2.44$}{[$+0.7$, $+4.3$]} & 80.6 & 80.2 & 78.9 & \cistack{$+1.33$}{[$-0.1$, $+2.9$]} \\
\bottomrule
\end{tabular}
\end{adjustbox}
\par\smallskip{\scriptsize $\Delta$: Original $-$ Re-indexed, with 95\% CI.}
\end{table}

\section{Limitations}
\label{sec:limits}

\paragraph{Serving} Completion latency can be hidden only when sufficient time and spare GPU capacity are available between turns. If the next question arrives before cache completion is finished, the remaining completion time can delay the next answer. The completed cache is not reused in single-turn sessions. Batched inference and multi-user serving were not evaluated.

\paragraph{Pre-encoder pruning} The completion of the cache is limited to the retained pool $P$; it cannot recover visual information that is discarded before the encoder. Because the pruning score uses spatial differences in mean RGB intensity, it can miss boundaries between colors with similar mean intensities and discard uniformly colored chart regions. It may retain most tokens in highly textured images.

\paragraph{Generality} The main evaluation covers three 7--8B models on a single RTX 5090 with batch size 1. Qwen2.5-VL was evaluated with a maximum of 1,280 visual tokens; performance at higher token budgets remains untested. The additional LLaVA-NeXT evaluation showed accuracy losses from pixel pruning and no statistically significant improvement from completion on the evaluated tasks (Supplementary Section~S5).

\paragraph{Evaluation} Accuracy and latency were measured with different attention implementations (Section~\ref{sec:setup}). Within each timing run, each stage was measured once per image. Answers averaged 2.5--2.9 tokens; performance in long-form generation was not evaluated. Independent questions and existing VQA questions with accumulated history may not capture the dependencies between questions in natural multi-turn conversations. The later-turn budget and resolution correction were chosen after inspecting the evaluation results, so those results are not fully independent of parameter selection. Resolution correction was subsequently checked on previously unused GQA and POPE images.

\section{Conclusion}
\label{sec:concl}

We presented REFILL, a training-free method that reduces computation for the first answer and then completes the visual KV cache for the retained token pool. 
REFILL speeds up the first answer by 1.39--1.43$\times$ on InternVL3 and InternVL3.5 and 1.16--1.17$\times$ on Qwen2.5-VL in GPU time, excluding CPU preprocessing. The mean accuracy of six tasks differs from inference without visual-token pruning by at most 1.2 points for both first and later turns. In document dialogs with accumulated history, completion improves later-turn accuracy over reusing the
visual cache pruned for the first question by 3.4--22.1 points in five of six model--task pairs, with statistically significant gains. 
Batched inference and multi-user serving remain to be evaluated.

\section*{CRediT authorship contribution statement}
\textbf{Minyoung Lee:} Conceptualization, Methodology, Software, Investigation, Formal analysis, Validation, Visualization, Writing -- original draft.
\textbf{Ki-Seok Chung:} Conceptualization, Supervision, Writing -- review \& editing.

\section*{Supplementary material}
The supplementary material is provided as a separate file and contains Supplementary Tables~S1--S5, Supplementary Fig.~S1 and the evaluation on LLaVA-NeXT-7B.

\section*{Declaration of competing interest}
The authors are preparing a patent application related to the method described in this paper. The authors declare that they have no other known competing financial interests or personal relationships that could have appeared to influence the work reported in this paper.

\section*{Data availability}
The code, configuration files and evaluation splits are available at \url{https://github.com/lmo970901/REFILL}. All benchmarks used in this study are publicly available.

\section*{Declaration of generative AI and AI-assisted technologies in the manuscript preparation process}
During the preparation of this work, the authors used Claude (Anthropic) to assist with editing the manuscript, writing analysis scripts, and checking the consistency of the reported numbers. After using this tool, the authors reviewed and edited the content as needed and take full responsibility for the content of the published article.

\section*{Acknowledgments}
This work was supported by the National Research Foundation of Korea (NRF) grant funded by the Korea government (MSIT) (RS-2024-00409492). The funding source had no involvement in the study design, analysis, writing, or the decision to submit the article.

\bibliography{refs}

\end{document}